\documentclass[11pt]{article}
\usepackage[preprint]{acl}
\usepackage{times}
\usepackage{latexsym}
\usepackage[T1]{fontenc}
\usepackage[utf8]{inputenc}
\usepackage{microtype}
\usepackage{inconsolata}
\usepackage{graphicx}
\usepackage{booktabs}
\usepackage{makecell}
\usepackage{multirow}
\usepackage{xspace}
\usepackage{amsmath,amssymb}
\usepackage{bm}
\usepackage{colortbl}
\usepackage{tabularx}
\usepackage[capitalize,noabbrev]{cleveref}
\crefname{appendix}{Appendix}{Appendices}

\newcommand{\method}{ReportCLIP\xspace}
\newcommand{\hlip}{HLIP\xspace}
\newcommand{\icl}{ItemizedCLIP\xspace}
\newcommand{\multisec}{Report View Sampling\xspace}
\newcommand{\partalign}{Partial-Report Alignment\xspace}

\newcommand{\nrm}[1]{\bar{#1}}
\newcommand{\Limp}{\mathcal{L}_{\text{imp}}}
\newcommand{\Lrep}{\mathcal{L}_{\text{rep}}}
\newcommand{\Lpart}{\mathcal{L}_{\text{part}}}

\newcommand{\ul}[1]{\underline{#1}}
\newcommand{\rotlab}[2]{\multirow{-#1}{*}{\rotatebox[origin=c]{90}{\footnotesize #2}}}
\definecolor{oursbg}{HTML}{E6F3FA}
\newcommand{\oursrow}{\rowcolor{oursbg}}

\newlength{\numw}
\newcolumntype{N}{>{\settowidth{\numw}{00.0}\raggedleft\arraybackslash}X<{\hspace*{\dimexpr(\hsize-\numw)/2\relax}}}
\newcommand{\hd}[1]{\multicolumn{1}{c}{#1}}

\newcommand{\stTrainStudies}{88{,}578}

\newcommand{\stValStudies}{3{,}762}

\newcommand{\stReportOverFiveTwelvePct}{0.6}

\newcommand{\stSentPerReport}{13.2}

\newcommand{\catNatBiomedCLIPAll}{55.0}
\newcommand{\catNatBiomedCLIPAtr}{56.1}
\newcommand{\catNatBiomedCLIPCong}{55.3}
\newcommand{\catNatBiomedCLIPCyst}{50.9}
\newcommand{\catNatBiomedCLIPHem}{57.4}
\newcommand{\catNatBiomedCLIPInfl}{51.4}
\newcommand{\catNatBiomedCLIPIsch}{48.3}
\newcommand{\catNatBiomedCLIPMass}{60.8}
\newcommand{\catNatBiomedCLIPPost}{57.4}
\newcommand{\catNatBiomedCLIPTum}{56.0}
\newcommand{\catNatBiomedCLIPVasc}{50.4}
\newcommand{\catNatConceptCLIPAll}{56.3}
\newcommand{\catNatConceptCLIPAtr}{57.5}
\newcommand{\catNatConceptCLIPCong}{55.4}
\newcommand{\catNatConceptCLIPCyst}{54.8}
\newcommand{\catNatConceptCLIPHem}{66.2}
\newcommand{\catNatConceptCLIPInfl}{53.4}
\newcommand{\catNatConceptCLIPIsch}{50.2}
\newcommand{\catNatConceptCLIPMass}{54.2}
\newcommand{\catNatConceptCLIPPost}{61.3}
\newcommand{\catNatConceptCLIPTum}{56.6}
\newcommand{\catNatConceptCLIPVasc}{48.4}

\newcommand{\catNatFullViTAll}{67.4}
\newcommand{\catNatFullViTAtr}{76.0}
\newcommand{\catNatFullViTCong}{73.5}
\newcommand{\catNatFullViTCyst}{59.8}
\newcommand{\catNatFullViTHem}{70.8}
\newcommand{\catNatFullViTInfl}{72.6}
\newcommand{\catNatFullViTIsch}{62.1}
\newcommand{\catNatFullViTMass}{71.8}
\newcommand{\catNatFullViTPost}{75.2}
\newcommand{\catNatFullViTTum}{62.5}
\newcommand{\catNatFullViTVasc}{57.6}
\newcommand{\catNatHLIPAll}{67.8}
\newcommand{\catNatHLIPAtr}{77.4}
\newcommand{\catNatHLIPCong}{73.6}
\newcommand{\catNatHLIPCyst}{60.1}
\newcommand{\catNatHLIPHem}{67.0}
\newcommand{\catNatHLIPInfl}{70.0}
\newcommand{\catNatHLIPIsch}{61.8}
\newcommand{\catNatHLIPMass}{66.5}
\newcommand{\catNatHLIPPost}{78.5}
\newcommand{\catNatHLIPTum}{65.2}
\newcommand{\catNatHLIPVasc}{58.6}
\newcommand{\catNatHLIPpubBAll}{73.7}
\newcommand{\catNatHLIPpubBAtr}{83.1}
\newcommand{\catNatHLIPpubBCong}{81.0}
\newcommand{\catNatHLIPpubBCyst}{60.9}
\newcommand{\catNatHLIPpubBHem}{68.3}
\newcommand{\catNatHLIPpubBInfl}{82.5}
\newcommand{\catNatHLIPpubBIsch}{67.2}
\newcommand{\catNatHLIPpubBMass}{74.1}
\newcommand{\catNatHLIPpubBPost}{85.6}
\newcommand{\catNatHLIPpubBTum}{73.1}
\newcommand{\catNatHLIPpubBVasc}{60.9}
\newcommand{\catNatHLIPpubBscanAll}{74.2}
\newcommand{\catNatHLIPpubBscanAtr}{82.6}
\newcommand{\catNatHLIPpubBscanCong}{81.3}
\newcommand{\catNatHLIPpubBscanCyst}{68.0}
\newcommand{\catNatHLIPpubBscanHem}{69.3}
\newcommand{\catNatHLIPpubBscanInfl}{76.8}
\newcommand{\catNatHLIPpubBscanIsch}{67.3}
\newcommand{\catNatHLIPpubBscanMass}{73.8}
\newcommand{\catNatHLIPpubBscanPost}{86.4}
\newcommand{\catNatHLIPpubBscanTum}{73.8}
\newcommand{\catNatHLIPpubBscanVasc}{59.4}
\newcommand{\catNatHLIPpubLAll}{74.6}
\newcommand{\catNatHLIPpubLAtr}{82.4}
\newcommand{\catNatHLIPpubLCong}{77.6}
\newcommand{\catNatHLIPpubLCyst}{65.3}
\newcommand{\catNatHLIPpubLHem}{70.7}
\newcommand{\catNatHLIPpubLInfl}{82.7}
\newcommand{\catNatHLIPpubLIsch}{71.1}
\newcommand{\catNatHLIPpubLMass}{74.2}
\newcommand{\catNatHLIPpubLPost}{87.9}
\newcommand{\catNatHLIPpubLTum}{72.7}
\newcommand{\catNatHLIPpubLVasc}{65.6}
\newcommand{\catNatHLIPpubLscanAll}{74.6}
\newcommand{\catNatHLIPpubLscanAtr}{82.1}
\newcommand{\catNatHLIPpubLscanCong}{81.3}
\newcommand{\catNatHLIPpubLscanCyst}{66.0}
\newcommand{\catNatHLIPpubLscanHem}{74.3}
\newcommand{\catNatHLIPpubLscanInfl}{79.5}
\newcommand{\catNatHLIPpubLscanIsch}{68.8}
\newcommand{\catNatHLIPpubLscanMass}{74.6}
\newcommand{\catNatHLIPpubLscanPost}{87.1}
\newcommand{\catNatHLIPpubLscanTum}{71.9}
\newcommand{\catNatHLIPpubLscanVasc}{64.0}
\newcommand{\catNatHLIPsliceAll}{68.4}
\newcommand{\catNatHLIPsliceAtr}{78.6}
\newcommand{\catNatHLIPsliceCong}{69.4}
\newcommand{\catNatHLIPsliceCyst}{60.7}
\newcommand{\catNatHLIPsliceHem}{72.2}
\newcommand{\catNatHLIPsliceInfl}{66.2}
\newcommand{\catNatHLIPsliceIsch}{62.4}
\newcommand{\catNatHLIPsliceMass}{64.0}
\newcommand{\catNatHLIPslicePost}{76.4}
\newcommand{\catNatHLIPsliceTum}{67.6}
\newcommand{\catNatHLIPsliceVasc}{59.2}
\newcommand{\catNatICLAll}{66.5}
\newcommand{\catNatICLAtr}{75.9}
\newcommand{\catNatICLCong}{69.7}
\newcommand{\catNatICLCyst}{52.7}
\newcommand{\catNatICLHem}{66.9}
\newcommand{\catNatICLInfl}{73.9}
\newcommand{\catNatICLIsch}{57.8}
\newcommand{\catNatICLMass}{70.9}
\newcommand{\catNatICLPost}{77.1}
\newcommand{\catNatICLTum}{63.9}
\newcommand{\catNatICLVasc}{58.6}
\newcommand{\catNatICLrelAll}{73.0}
\newcommand{\catNatICLrelAtr}{82.2}
\newcommand{\catNatICLrelCong}{78.5}
\newcommand{\catNatICLrelCyst}{64.8}
\newcommand{\catNatICLrelHem}{65.8}
\newcommand{\catNatICLrelInfl}{73.2}
\newcommand{\catNatICLrelIsch}{68.1}
\newcommand{\catNatICLrelMass}{65.6}
\newcommand{\catNatICLrelPost}{83.3}
\newcommand{\catNatICLrelTum}{75.8}
\newcommand{\catNatICLrelVasc}{60.3}
\newcommand{\catNatPrimaAll}{57.1}
\newcommand{\catNatPrimaAtr}{67.2}
\newcommand{\catNatPrimaCong}{56.4}
\newcommand{\catNatPrimaCyst}{50.3}
\newcommand{\catNatPrimaHem}{58.9}
\newcommand{\catNatPrimaInfl}{64.5}
\newcommand{\catNatPrimaIsch}{50.0}
\newcommand{\catNatPrimaMass}{52.9}
\newcommand{\catNatPrimaPost}{51.7}
\newcommand{\catNatPrimaTum}{58.6}
\newcommand{\catNatPrimaVasc}{52.5}

\newcommand{\catNatRCFAll}{70.6}
\newcommand{\catNatRCFAtr}{79.6}
\newcommand{\catNatRCFCong}{75.0}
\newcommand{\catNatRCFCyst}{63.9}
\newcommand{\catNatRCFHem}{71.7}
\newcommand{\catNatRCFInfl}{78.9}
\newcommand{\catNatRCFIsch}{63.3}
\newcommand{\catNatRCFMass}{73.2}
\newcommand{\catNatRCFPost}{80.0}

\newcommand{\catNatRCFTum}{67.4}
\newcommand{\catNatRCFVasc}{58.2}

\newcommand{\catNdcgBiomedCLIPAll}{7.0}
\newcommand{\catNdcgBiomedCLIPAtr}{13.9}
\newcommand{\catNdcgBiomedCLIPCong}{1.1}
\newcommand{\catNdcgBiomedCLIPCyst}{1.6}
\newcommand{\catNdcgBiomedCLIPHem}{3.4}
\newcommand{\catNdcgBiomedCLIPInfl}{2.2}
\newcommand{\catNdcgBiomedCLIPIsch}{11.2}
\newcommand{\catNdcgBiomedCLIPMass}{15.6}
\newcommand{\catNdcgBiomedCLIPPost}{12.5}
\newcommand{\catNdcgBiomedCLIPTum}{5.1}
\newcommand{\catNdcgBiomedCLIPVasc}{0.3}
\newcommand{\catNdcgConceptCLIPAll}{9.7}
\newcommand{\catNdcgConceptCLIPAtr}{19.9}
\newcommand{\catNdcgConceptCLIPCong}{1.2}
\newcommand{\catNdcgConceptCLIPCyst}{2.1}
\newcommand{\catNdcgConceptCLIPHem}{5.4}
\newcommand{\catNdcgConceptCLIPInfl}{2.9}
\newcommand{\catNdcgConceptCLIPIsch}{14.6}
\newcommand{\catNdcgConceptCLIPMass}{18.4}
\newcommand{\catNdcgConceptCLIPPost}{20.2}
\newcommand{\catNdcgConceptCLIPTum}{7.0}
\newcommand{\catNdcgConceptCLIPVasc}{0.5}

\newcommand{\catNdcgFullViTAll}{10.7}
\newcommand{\catNdcgFullViTAtr}{23.1}
\newcommand{\catNdcgFullViTCong}{2.4}
\newcommand{\catNdcgFullViTCyst}{2.5}
\newcommand{\catNdcgFullViTHem}{6.4}
\newcommand{\catNdcgFullViTInfl}{7.4}
\newcommand{\catNdcgFullViTIsch}{18.5}
\newcommand{\catNdcgFullViTMass}{19.6}
\newcommand{\catNdcgFullViTPost}{18.3}
\newcommand{\catNdcgFullViTTum}{7.1}
\newcommand{\catNdcgFullViTVasc}{0.6}
\newcommand{\catNdcgHLIPAll}{13.1}
\newcommand{\catNdcgHLIPAtr}{26.2}
\newcommand{\catNdcgHLIPCong}{3.8}
\newcommand{\catNdcgHLIPCyst}{3.9}
\newcommand{\catNdcgHLIPHem}{8.9}
\newcommand{\catNdcgHLIPInfl}{9.5}
\newcommand{\catNdcgHLIPIsch}{19.5}
\newcommand{\catNdcgHLIPMass}{23.1}
\newcommand{\catNdcgHLIPPost}{24.5}
\newcommand{\catNdcgHLIPTum}{8.9}
\newcommand{\catNdcgHLIPVasc}{0.5}
\newcommand{\catNdcgHLIPpubBAll}{16.5}
\newcommand{\catNdcgHLIPpubBAtr}{28.5}
\newcommand{\catNdcgHLIPpubBCong}{5.4}
\newcommand{\catNdcgHLIPpubBCyst}{4.6}
\newcommand{\catNdcgHLIPpubBHem}{12.6}
\newcommand{\catNdcgHLIPpubBInfl}{12.0}
\newcommand{\catNdcgHLIPpubBIsch}{20.8}
\newcommand{\catNdcgHLIPpubBMass}{31.3}
\newcommand{\catNdcgHLIPpubBPost}{32.6}
\newcommand{\catNdcgHLIPpubBTum}{12.4}
\newcommand{\catNdcgHLIPpubBVasc}{1.4}
\newcommand{\catNdcgHLIPpubBscanAll}{16.7}
\newcommand{\catNdcgHLIPpubBscanAtr}{28.6}
\newcommand{\catNdcgHLIPpubBscanCong}{6.5}
\newcommand{\catNdcgHLIPpubBscanCyst}{4.7}
\newcommand{\catNdcgHLIPpubBscanHem}{13.1}
\newcommand{\catNdcgHLIPpubBscanInfl}{12.7}
\newcommand{\catNdcgHLIPpubBscanIsch}{21.3}
\newcommand{\catNdcgHLIPpubBscanMass}{30.5}
\newcommand{\catNdcgHLIPpubBscanPost}{33.4}
\newcommand{\catNdcgHLIPpubBscanTum}{12.3}
\newcommand{\catNdcgHLIPpubBscanVasc}{1.5}
\newcommand{\catNdcgHLIPpubLAll}{16.7}
\newcommand{\catNdcgHLIPpubLAtr}{29.1}
\newcommand{\catNdcgHLIPpubLCong}{6.0}
\newcommand{\catNdcgHLIPpubLCyst}{5.0}
\newcommand{\catNdcgHLIPpubLHem}{12.4}
\newcommand{\catNdcgHLIPpubLInfl}{13.3}
\newcommand{\catNdcgHLIPpubLIsch}{21.1}
\newcommand{\catNdcgHLIPpubLMass}{30.7}
\newcommand{\catNdcgHLIPpubLPost}{32.8}
\newcommand{\catNdcgHLIPpubLTum}{12.4}
\newcommand{\catNdcgHLIPpubLVasc}{2.9}
\newcommand{\catNdcgHLIPpubLscanAll}{17.1}
\newcommand{\catNdcgHLIPpubLscanAtr}{29.7}
\newcommand{\catNdcgHLIPpubLscanCong}{6.5}
\newcommand{\catNdcgHLIPpubLscanCyst}{4.2}
\newcommand{\catNdcgHLIPpubLscanHem}{11.0}
\newcommand{\catNdcgHLIPpubLscanInfl}{14.9}
\newcommand{\catNdcgHLIPpubLscanIsch}{20.7}
\newcommand{\catNdcgHLIPpubLscanMass}{32.0}
\newcommand{\catNdcgHLIPpubLscanPost}{33.8}
\newcommand{\catNdcgHLIPpubLscanTum}{13.7}
\newcommand{\catNdcgHLIPpubLscanVasc}{1.2}
\newcommand{\catNdcgHLIPsliceAll}{12.7}
\newcommand{\catNdcgHLIPsliceAtr}{25.8}
\newcommand{\catNdcgHLIPsliceCong}{3.6}
\newcommand{\catNdcgHLIPsliceCyst}{3.6}
\newcommand{\catNdcgHLIPsliceHem}{8.5}
\newcommand{\catNdcgHLIPsliceInfl}{9.6}
\newcommand{\catNdcgHLIPsliceIsch}{19.0}
\newcommand{\catNdcgHLIPsliceMass}{22.8}
\newcommand{\catNdcgHLIPslicePost}{22.8}
\newcommand{\catNdcgHLIPsliceTum}{8.7}
\newcommand{\catNdcgHLIPsliceVasc}{0.3}
\newcommand{\catNdcgICLAll}{9.2}
\newcommand{\catNdcgICLAtr}{21.9}
\newcommand{\catNdcgICLCong}{1.0}
\newcommand{\catNdcgICLCyst}{2.8}
\newcommand{\catNdcgICLHem}{5.1}
\newcommand{\catNdcgICLInfl}{3.1}
\newcommand{\catNdcgICLIsch}{17.4}
\newcommand{\catNdcgICLMass}{15.3}
\newcommand{\catNdcgICLPost}{15.2}
\newcommand{\catNdcgICLTum}{6.0}
\newcommand{\catNdcgICLVasc}{0.9}
\newcommand{\catNdcgICLrelAll}{10.5}
\newcommand{\catNdcgICLrelAtr}{21.9}
\newcommand{\catNdcgICLrelCong}{0.7}
\newcommand{\catNdcgICLrelCyst}{1.7}
\newcommand{\catNdcgICLrelHem}{5.6}
\newcommand{\catNdcgICLrelInfl}{2.4}
\newcommand{\catNdcgICLrelIsch}{16.0}
\newcommand{\catNdcgICLrelMass}{20.8}
\newcommand{\catNdcgICLrelPost}{21.3}
\newcommand{\catNdcgICLrelTum}{7.7}
\newcommand{\catNdcgICLrelVasc}{0.6}
\newcommand{\catNdcgPrimaAll}{7.6}
\newcommand{\catNdcgPrimaAtr}{20.6}
\newcommand{\catNdcgPrimaCong}{1.0}
\newcommand{\catNdcgPrimaCyst}{1.3}
\newcommand{\catNdcgPrimaHem}{3.5}
\newcommand{\catNdcgPrimaInfl}{0.6}
\newcommand{\catNdcgPrimaIsch}{14.6}
\newcommand{\catNdcgPrimaMass}{12.9}
\newcommand{\catNdcgPrimaPost}{9.3}
\newcommand{\catNdcgPrimaTum}{5.5}
\newcommand{\catNdcgPrimaVasc}{0.5}

\newcommand{\catNdcgRCFAll}{14.0}
\newcommand{\catNdcgRCFAtr}{27.9}
\newcommand{\catNdcgRCFCong}{4.2}
\newcommand{\catNdcgRCFCyst}{3.7}
\newcommand{\catNdcgRCFHem}{9.4}
\newcommand{\catNdcgRCFInfl}{11.7}
\newcommand{\catNdcgRCFIsch}{20.1}
\newcommand{\catNdcgRCFMass}{23.1}
\newcommand{\catNdcgRCFPost}{26.3}

\newcommand{\catNdcgRCFTum}{10.1}
\newcommand{\catNdcgRCFVasc}{1.3}

\newcommand{\ccLongRone}{0.2}

\newcommand{\ccPctOverSeventySeven}{99.9}

\newcommand{\dValSliceRone}{\ensuremath{-1.6}}

\newcommand{\nBinScanA}{36}
\newcommand{\nBinScanB}{1{,}066}
\newcommand{\nBinScanC}{1{,}560}
\newcommand{\nBinScanD}{2{,}887}
\newcommand{\nBinTokA}{503}
\newcommand{\nBinTokB}{2{,}792}
\newcommand{\nBinTokC}{1{,}335}
\newcommand{\nBinTokD}{919}
\newcommand{\nEligAll}{52}
\newcommand{\nEligAtr}{7}
\newcommand{\nEligCong}{4}
\newcommand{\nEligCyst}{4}
\newcommand{\nEligHem}{5}
\newcommand{\nEligInfl}{2}
\newcommand{\nEligIsch}{4}
\newcommand{\nEligMass}{4}
\newcommand{\nEligPost}{4}
\newcommand{\nEligTum}{14}
\newcommand{\nEligVasc}{4}
\newcommand{\nTestPatients}{4{,}993}
\newcommand{\nTestQueries}{5{,}549}
\newcommand{\nVibmrStudies}{728}

\newcommand{\pmBiomedCLIPItor}{0.0}
\newcommand{\pmBiomedCLIPItorRfive}{0.2}
\newcommand{\pmBiomedCLIPItorRten}{0.4}

\newcommand{\pmBiomedCLIPRfive}{0.3}
\newcommand{\pmBiomedCLIPRone}{0.0}
\newcommand{\pmBiomedCLIPRoneF}{0.0}
\newcommand{\pmBiomedCLIPRten}{0.5}

\newcommand{\pmConceptCLIPItor}{0.0}
\newcommand{\pmConceptCLIPItorRfive}{0.1}
\newcommand{\pmConceptCLIPItorRten}{0.3}

\newcommand{\pmConceptCLIPRfive}{0.5}
\newcommand{\pmConceptCLIPRone}{0.1}
\newcommand{\pmConceptCLIPRoneF}{0.1}
\newcommand{\pmConceptCLIPRten}{0.8}

\newcommand{\pmFlatLongFoRone}{16.8}
\newcommand{\pmFlatLongItor}{16.0}
\newcommand{\pmFlatLongItorRfive}{35.8}
\newcommand{\pmFlatLongItorRten}{45.7}
\newcommand{\pmFlatLongNDCG}{12.6}
\newcommand{\pmFlatLongRfive}{36.6}
\newcommand{\pmFlatLongRone}{16.8}

\newcommand{\pmFlatLongRten}{46.4}
\newcommand{\pmFlatLongWGn}{68.1}

\newcommand{\pmFullViTItor}{11.4}
\newcommand{\pmFullViTItorRfive}{29.1}
\newcommand{\pmFullViTItorRten}{38.5}

\newcommand{\pmFullViTRfive}{29.2}
\newcommand{\pmFullViTRone}{11.8}
\newcommand{\pmFullViTRoneF}{11.8}
\newcommand{\pmFullViTRten}{39.1}

\newcommand{\pmHLIPItor}{15.1}
\newcommand{\pmHLIPItorRfive}{34.6}
\newcommand{\pmHLIPItorRten}{45.0}

\newcommand{\pmHLIPRfive}{35.4}
\newcommand{\pmHLIPRone}{15.4}
\newcommand{\pmHLIPRoneF}{15.5}
\newcommand{\pmHLIPRten}{45.4}

\newcommand{\pmHLIPpubBItor}{5.0}
\newcommand{\pmHLIPpubBItorRfive}{10.1}
\newcommand{\pmHLIPpubBItorRten}{13.3}

\newcommand{\pmHLIPpubBRfive}{12.3}
\newcommand{\pmHLIPpubBRone}{5.5}
\newcommand{\pmHLIPpubBRoneF}{5.4}
\newcommand{\pmHLIPpubBRten}{16.1}

\newcommand{\pmHLIPpubBscanItor}{4.0}
\newcommand{\pmHLIPpubBscanItorRfive}{10.1}
\newcommand{\pmHLIPpubBscanItorRten}{13.0}

\newcommand{\pmHLIPpubBscanRfive}{11.5}
\newcommand{\pmHLIPpubBscanRone}{5.2}
\newcommand{\pmHLIPpubBscanRoneF}{5.0}
\newcommand{\pmHLIPpubBscanRten}{15.2}

\newcommand{\pmHLIPpubLItor}{5.2}
\newcommand{\pmHLIPpubLItorRfive}{11.9}
\newcommand{\pmHLIPpubLItorRten}{15.1}

\newcommand{\pmHLIPpubLRfive}{12.9}
\newcommand{\pmHLIPpubLRone}{5.9}
\newcommand{\pmHLIPpubLRoneF}{6.0}
\newcommand{\pmHLIPpubLRten}{16.9}

\newcommand{\pmHLIPpubLscanItor}{5.4}
\newcommand{\pmHLIPpubLscanItorRfive}{11.2}
\newcommand{\pmHLIPpubLscanItorRten}{14.3}

\newcommand{\pmHLIPpubLscanRfive}{12.0}
\newcommand{\pmHLIPpubLscanRone}{5.7}
\newcommand{\pmHLIPpubLscanRoneF}{5.3}
\newcommand{\pmHLIPpubLscanRten}{15.3}

\newcommand{\pmHLIPsliceItor}{14.0}
\newcommand{\pmHLIPsliceItorRfive}{32.7}
\newcommand{\pmHLIPsliceItorRten}{43.2}

\newcommand{\pmHLIPsliceRfive}{33.5}
\newcommand{\pmHLIPsliceRone}{14.5}
\newcommand{\pmHLIPsliceRoneF}{14.2}
\newcommand{\pmHLIPsliceRten}{43.4}

\newcommand{\pmICLItor}{7.9}
\newcommand{\pmICLItorRfive}{14.0}
\newcommand{\pmICLItorRten}{18.7}

\newcommand{\pmICLRfive}{18.6}
\newcommand{\pmICLRone}{7.4}
\newcommand{\pmICLRoneF}{7.4}
\newcommand{\pmICLRten}{25.0}

\newcommand{\pmICLrelItor}{1.2}
\newcommand{\pmICLrelItorRfive}{3.9}
\newcommand{\pmICLrelItorRten}{6.9}

\newcommand{\pmICLrelRfive}{10.5}
\newcommand{\pmICLrelRone}{4.5}
\newcommand{\pmICLrelRoneF}{4.5}
\newcommand{\pmICLrelRten}{14.2}

\newcommand{\pmPrimaItor}{0.0}
\newcommand{\pmPrimaItorRfive}{0.2}
\newcommand{\pmPrimaItorRten}{0.6}

\newcommand{\pmPrimaRfive}{0.5}
\newcommand{\pmPrimaRone}{0.2}
\newcommand{\pmPrimaRoneF}{0.2}
\newcommand{\pmPrimaRten}{0.8}

\newcommand{\pmRCAugFoRone}{20.0}
\newcommand{\pmRCAugItor}{20.6}
\newcommand{\pmRCAugItorRfive}{42.2}
\newcommand{\pmRCAugItorRten}{51.9}
\newcommand{\pmRCAugNDCG}{13.9}
\newcommand{\pmRCAugRfive}{41.8}
\newcommand{\pmRCAugRone}{20.5}

\newcommand{\pmRCAugRten}{52.2}
\newcommand{\pmRCAugWGn}{69.1}
\newcommand{\pmRCFFoRone}{24.4}
\newcommand{\pmRCFItor}{24.5}
\newcommand{\pmRCFItorRfive}{47.1}
\newcommand{\pmRCFItorRten}{56.4}
\newcommand{\pmRCFNDCG}{14.0}
\newcommand{\pmRCFRfive}{46.7}
\newcommand{\pmRCFRone}{25.0}

\newcommand{\pmRCFRten}{56.8}

\newcommand{\pmRCFSliceFoRone}{22.6}
\newcommand{\pmRCFSliceItor}{23.4}
\newcommand{\pmRCFSliceItorRfive}{45.0}
\newcommand{\pmRCFSliceItorRten}{55.6}
\newcommand{\pmRCFSliceNDCG}{14.3}
\newcommand{\pmRCFSliceRfive}{45.4}
\newcommand{\pmRCFSliceRone}{23.2}

\newcommand{\pmRCFSliceRten}{55.6}
\newcommand{\pmRCFSliceWGn}{70.4}
\newcommand{\pmRCFWGn}{70.6}
\newcommand{\pmRCMSFoRone}{22.5}
\newcommand{\pmRCMSItor}{23.4}
\newcommand{\pmRCMSItorRfive}{45.7}
\newcommand{\pmRCMSItorRten}{55.9}
\newcommand{\pmRCMSNDCG}{13.9}
\newcommand{\pmRCMSRfive}{45.4}
\newcommand{\pmRCMSRone}{23.0}

\newcommand{\pmRCMSRten}{56.1}
\newcommand{\pmRCMSWGn}{70.7}

\newcommand{\ppBiomedCLIPShuf}{0.0}
\newcommand{\ppBiomedCLIPSoneRten}{0.5}
\newcommand{\ppBiomedCLIPSthreeRten}{0.5}
\newcommand{\ppConceptCLIPShuf}{0.1}
\newcommand{\ppConceptCLIPSoneRten}{0.6}
\newcommand{\ppConceptCLIPSthreeRten}{0.8}
\newcommand{\ppFlatLongShuf}{16.1}
\newcommand{\ppFlatLongSoneRten}{9.2}
\newcommand{\ppFlatLongSthreeRten}{15.8}
\newcommand{\ppFullViTShuf}{10.6}
\newcommand{\ppFullViTSoneRten}{8.5}
\newcommand{\ppFullViTSthreeRten}{13.7}
\newcommand{\ppHLIPShuf}{13.9}
\newcommand{\ppHLIPSoneRten}{9.7}
\newcommand{\ppHLIPSthreeRten}{15.5}
\newcommand{\ppHLIPpubBShuf}{5.1}
\newcommand{\ppHLIPpubBSoneRten}{5.2}
\newcommand{\ppHLIPpubBSthreeRten}{8.3}
\newcommand{\ppHLIPpubBscanShuf}{5.0}
\newcommand{\ppHLIPpubBscanSoneRten}{5.1}
\newcommand{\ppHLIPpubBscanSthreeRten}{8.4}
\newcommand{\ppHLIPpubLShuf}{5.7}
\newcommand{\ppHLIPpubLSoneRten}{5.6}
\newcommand{\ppHLIPpubLSthreeRten}{9.1}
\newcommand{\ppHLIPpubLscanShuf}{5.3}
\newcommand{\ppHLIPpubLscanSoneRten}{5.2}
\newcommand{\ppHLIPpubLscanSthreeRten}{8.5}
\newcommand{\ppHLIPsliceShuf}{12.9}
\newcommand{\ppHLIPsliceSoneRten}{9.9}
\newcommand{\ppHLIPsliceSthreeRten}{15.6}
\newcommand{\ppICLShuf}{1.5}
\newcommand{\ppICLSoneRten}{6.4}
\newcommand{\ppICLSthreeRten}{4.3}
\newcommand{\ppICLrelShuf}{3.4}
\newcommand{\ppICLrelSoneRten}{5.4}
\newcommand{\ppICLrelSthreeRten}{6.4}
\newcommand{\ppPrimaShuf}{0.2}
\newcommand{\ppPrimaSoneRten}{0.5}
\newcommand{\ppPrimaSthreeRten}{0.8}
\newcommand{\ppRCAugShuf}{20.1}
\newcommand{\ppRCAugSoneRten}{10.5}
\newcommand{\ppRCAugSthreeRten}{16.9}
\newcommand{\ppRCFShuf}{25.0}
\newcommand{\ppRCFSliceShuf}{23.4}
\newcommand{\ppRCFSliceSoneRten}{17.5}
\newcommand{\ppRCFSliceSthreeRten}{26.5}
\newcommand{\ppRCFSoneRten}{18.6}
\newcommand{\ppRCFSthreeRten}{27.2}
\newcommand{\ppRCMSShuf}{23.3}
\newcommand{\ppRCMSSoneRten}{11.0}
\newcommand{\ppRCMSSthreeRten}{18.5}

\newcommand{\prItemsRone}{0.1}

\newcommand{\prPctOverTwoHundred}{68}
\newcommand{\sgBiomedCLIPScanA}{0.0}
\newcommand{\sgBiomedCLIPScanB}{0.0}
\newcommand{\sgBiomedCLIPScanC}{0.1}
\newcommand{\sgBiomedCLIPScanD}{0.0}
\newcommand{\sgBiomedCLIPTokA}{0.0}
\newcommand{\sgBiomedCLIPTokB}{0.0}
\newcommand{\sgBiomedCLIPTokC}{0.0}
\newcommand{\sgBiomedCLIPTokD}{0.1}
\newcommand{\sgConceptCLIPScanA}{2.8}
\newcommand{\sgConceptCLIPScanB}{0.1}
\newcommand{\sgConceptCLIPScanC}{0.1}
\newcommand{\sgConceptCLIPScanD}{0.1}
\newcommand{\sgConceptCLIPTokA}{0.0}
\newcommand{\sgConceptCLIPTokB}{0.1}
\newcommand{\sgConceptCLIPTokC}{0.1}
\newcommand{\sgConceptCLIPTokD}{0.3}

\newcommand{\sgFlatLongTokA}{5.4}

\newcommand{\sgFlatLongTokD}{28.8}
\newcommand{\sgFullViTScanA}{25.0}
\newcommand{\sgFullViTScanB}{12.0}
\newcommand{\sgFullViTScanC}{11.1}
\newcommand{\sgFullViTScanD}{12.0}
\newcommand{\sgFullViTTokA}{3.4}
\newcommand{\sgFullViTTokB}{9.8}
\newcommand{\sgFullViTTokC}{14.2}
\newcommand{\sgFullViTTokD}{19.2}
\newcommand{\sgHLIPScanA}{5.6}
\newcommand{\sgHLIPScanB}{13.2}
\newcommand{\sgHLIPScanC}{14.4}
\newcommand{\sgHLIPScanD}{16.9}
\newcommand{\sgHLIPTokA}{7.0}
\newcommand{\sgHLIPTokB}{12.9}
\newcommand{\sgHLIPTokC}{19.3}
\newcommand{\sgHLIPTokD}{22.1}
\newcommand{\sgHLIPpubBScanA}{5.6}
\newcommand{\sgHLIPpubBScanB}{2.5}
\newcommand{\sgHLIPpubBScanC}{4.1}
\newcommand{\sgHLIPpubBScanD}{7.4}
\newcommand{\sgHLIPpubBTokA}{3.0}
\newcommand{\sgHLIPpubBTokB}{4.9}
\newcommand{\sgHLIPpubBTokC}{7.0}
\newcommand{\sgHLIPpubBTokD}{6.9}
\newcommand{\sgHLIPpubBscanScanA}{5.6}
\newcommand{\sgHLIPpubBscanScanB}{2.4}
\newcommand{\sgHLIPpubBscanScanC}{4.3}
\newcommand{\sgHLIPpubBscanScanD}{6.8}
\newcommand{\sgHLIPpubBscanTokA}{2.2}
\newcommand{\sgHLIPpubBscanTokB}{4.9}
\newcommand{\sgHLIPpubBscanTokC}{6.0}
\newcommand{\sgHLIPpubBscanTokD}{6.7}
\newcommand{\sgHLIPpubLScanA}{2.8}
\newcommand{\sgHLIPpubLScanB}{3.2}
\newcommand{\sgHLIPpubLScanC}{4.7}
\newcommand{\sgHLIPpubLScanD}{7.7}
\newcommand{\sgHLIPpubLTokA}{3.4}
\newcommand{\sgHLIPpubLTokB}{5.2}
\newcommand{\sgHLIPpubLTokC}{7.2}
\newcommand{\sgHLIPpubLTokD}{7.9}
\newcommand{\sgHLIPpubLscanScanA}{2.8}
\newcommand{\sgHLIPpubLscanScanB}{2.7}
\newcommand{\sgHLIPpubLscanScanC}{4.6}
\newcommand{\sgHLIPpubLscanScanD}{7.6}
\newcommand{\sgHLIPpubLscanTokA}{1.8}
\newcommand{\sgHLIPpubLscanTokB}{5.2}
\newcommand{\sgHLIPpubLscanTokC}{6.7}
\newcommand{\sgHLIPpubLscanTokD}{8.4}
\newcommand{\sgHLIPsliceScanA}{16.7}
\newcommand{\sgHLIPsliceScanB}{13.9}
\newcommand{\sgHLIPsliceScanC}{14.2}
\newcommand{\sgHLIPsliceScanD}{14.8}
\newcommand{\sgHLIPsliceTokA}{6.0}
\newcommand{\sgHLIPsliceTokB}{11.3}
\newcommand{\sgHLIPsliceTokC}{18.3}
\newcommand{\sgHLIPsliceTokD}{23.3}
\newcommand{\sgICLScanA}{0.0}
\newcommand{\sgICLScanB}{9.4}
\newcommand{\sgICLScanC}{7.9}
\newcommand{\sgICLScanD}{6.4}
\newcommand{\sgICLTokA}{2.4}
\newcommand{\sgICLTokB}{5.3}
\newcommand{\sgICLTokC}{9.6}
\newcommand{\sgICLTokD}{13.4}
\newcommand{\sgICLrelScanA}{0.0}
\newcommand{\sgICLrelScanB}{2.4}
\newcommand{\sgICLrelScanC}{3.7}
\newcommand{\sgICLrelScanD}{5.8}
\newcommand{\sgICLrelTokA}{0.8}
\newcommand{\sgICLrelTokB}{3.3}
\newcommand{\sgICLrelTokC}{6.1}
\newcommand{\sgICLrelTokD}{8.1}
\newcommand{\sgPrimaScanA}{0.0}
\newcommand{\sgPrimaScanB}{0.1}
\newcommand{\sgPrimaScanC}{0.3}
\newcommand{\sgPrimaScanD}{0.1}
\newcommand{\sgPrimaTokA}{0.0}
\newcommand{\sgPrimaTokB}{0.2}
\newcommand{\sgPrimaTokC}{0.3}
\newcommand{\sgPrimaTokD}{0.1}

\newcommand{\sgRCAugTokA}{6.0}

\newcommand{\sgRCAugTokD}{31.9}
\newcommand{\sgRCFScanA}{25.0}
\newcommand{\sgRCFScanB}{26.0}
\newcommand{\sgRCFScanC}{24.3}
\newcommand{\sgRCFScanD}{25.0}

\newcommand{\sgRCFSliceTokA}{8.5}

\newcommand{\sgRCFSliceTokD}{36.5}
\newcommand{\sgRCFTokA}{9.1}
\newcommand{\sgRCFTokB}{19.1}
\newcommand{\sgRCFTokC}{32.0}
\newcommand{\sgRCFTokD}{41.5}

\newcommand{\sgRCMSTokA}{9.9}

\newcommand{\sgRCMSTokD}{36.8}

\newcommand{\vbFullViTItor}{3.4}
\newcommand{\vbFullViTItorRfive}{10.9}
\newcommand{\vbFullViTItorRten}{16.8}
\newcommand{\vbFullViTRfive}{10.3}
\newcommand{\vbFullViTRone}{3.4}
\newcommand{\vbFullViTRten}{16.6}
\newcommand{\vbHLIPItor}{6.2}
\newcommand{\vbHLIPItorRfive}{17.3}
\newcommand{\vbHLIPItorRten}{25.7}
\newcommand{\vbHLIPRfive}{15.0}
\newcommand{\vbHLIPRone}{4.8}
\newcommand{\vbHLIPRten}{23.8}
\newcommand{\vbHLIPsliceItor}{4.7}
\newcommand{\vbHLIPsliceItorRfive}{15.2}
\newcommand{\vbHLIPsliceItorRten}{22.5}
\newcommand{\vbHLIPsliceRfive}{15.4}
\newcommand{\vbHLIPsliceRone}{4.8}
\newcommand{\vbHLIPsliceRten}{21.6}
\newcommand{\vbICLItor}{2.5}
\newcommand{\vbICLItorRfive}{6.2}
\newcommand{\vbICLItorRten}{10.3}
\newcommand{\vbICLRfive}{11.5}
\newcommand{\vbICLRone}{3.4}
\newcommand{\vbICLRten}{16.8}
\newcommand{\vbRCFItor}{6.7}
\newcommand{\vbRCFItorRfive}{19.1}
\newcommand{\vbRCFItorRten}{26.2}
\newcommand{\vbRCFRfive}{19.9}
\newcommand{\vbRCFRone}{7.6}
\newcommand{\vbRCFRten}{29.0}

\title{ReportCLIP: Learning 3D Brain MRI Representations from Full and Partial Radiology~Reports}

\author{Junhyeok Lee$^{1,2}$, Kyu Sung Choi$^{1,2}$ \\
  $^{1}$Seoul National University \quad $^{2}$Seoul National University Hospital}

\begin{document}
\maketitle

\begin{abstract}
Vision-language models for 3D brain MRI typically align each study with one fixed report text and give no direct supervision for individual findings.
Yet a radiology report lists distinct findings across sequences, so reordered reports and single finding sentences remain valid descriptions of the exam.
We propose \method, which trains one whole-study MRI embedding directly on full and partial views of its report.
\multisec draws a new full-report view at every step by reordering sentences and optionally appending Impression.
Because recurring normal-anatomy sentences identify no study and shared findings create batch false negatives, \partalign samples non-template Findings subsets and excludes batch negatives whose reports contain them.
On the MR-RATE test split, \method ranks the correct study first for \pmRCFRone\% of full reports, against \pmHLIPRone\% for the best baseline on the same studies.
Longer context, 3D augmentation, and patch dropout reach \pmRCAugRone\%, and our report-view targets add the rest.
From one Findings sentence, \method ranks the correct study in the top ten for \ppRCFSoneRten\% of queries, versus \ppRCMSSoneRten\% without \partalign and at most \ppHLIPsliceSoneRten\% for baselines.
Full and partial report views thus improve both whole-report and sentence-level retrieval on a single study embedding directly from raw reports.
\end{abstract}

\section{Introduction}
\label{sec:intro}

\begin{figure}[t]
\centering
\includegraphics[width=\columnwidth]{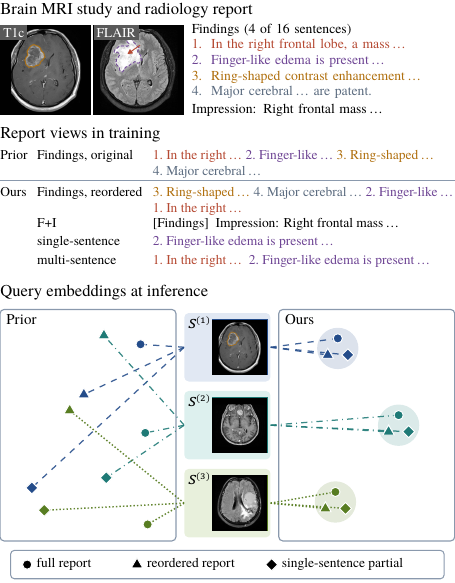}
\caption{Report views of a brain MRI study. Top, post-contrast T1-weighted (T1c) and fluid-attenuated inversion recovery (FLAIR) slices with numbered Findings and Impression. Middle, training report targets in \hlip (Prior) and \method (Ours), where F+I appends Impression to Findings. Bottom, schematic query embeddings at inference.}
\label{fig:teaser}
\end{figure}

Clinical brain magnetic resonance imaging (MRI) combines multiple 3D sequences to assess neurological disease, making manual annotation costly at scale \citep{zhao2026hlip}.
Routine radiology reports instead supervise contrastive language-image training directly, supporting case retrieval and zero-shot classification as in volumetric CT \citep{radford2021clip,zhang2022convirt,hamamci2026ctrate,blankemeier2026merlin}.
Recent models learn from clinical brain MRI \citep{lyu2026prima,kondepudi2026neurovfm,zhao2026hlip}, and the public MR-RATE dataset \citep{forithmus2026mrrate} supports reproducible training and evaluation.

A brain MRI report, however, is not a caption.
Image captions paraphrase one scene, whereas a report lists distinct findings across sequences \citep{lyu2026itemizedclip}.
In MR-RATE, Findings averages \stSentPerReport{} sentences, and Impression synthesizes the conclusion \citep{liu2025imitate}.
A section keeps its meaning under sentence reordering \citep{boecking2022biovil}, and informative Findings subsets describe valid aspects of the exam \citep{zhang2022convirt}.
One report thus holds many valid full and partial descriptions of a study.

These partial descriptions matter in practice.
Case search often starts from one suspected finding before a full report exists, where an omitted tumor or hemorrhage can be critical \citep{lyu2026itemizedclip}.
Training on full reports alone need not encode every finding, as a few distinctive cues suffice within a batch \citep{boecking2022biovil}.

Current whole-study models leave this need open or meet it at an inference cost.
\hlip \citep{zhao2026hlip} aligns each study with its full Findings as one fixed text and gives no supervision for single Findings sentences.
\icl \citep{lyu2026itemizedclip} supervises individual findings with items extracted by a large language model (LLM) and text-conditioned cross-attention, which precludes dot-product search over stored study embeddings.
Methods for chest radiographs draw training text from the report itself, either as one sampled sentence \citep{zhang2022convirt} or as a section with shuffled sentences \citep{boecking2022biovil}.
Neither trains on full and partial reports together, and two difficulties remain.
Many sentences state normal anatomy and recur across reports, so they identify no study.
Others hold for several studies in a batch, and contrastive training pushes those studies away from text that describes them \citep{boecking2022biovil,shui2025fvlm}.

We propose \method, which aligns one whole-study embedding directly with multiple full and partial \emph{report views} drawn from its clinical report (\cref{fig:teaser}).
\textbf{\multisec} draws a new full-report view at every step, reordering sentences and optionally appending Impression.
\textbf{\partalign} addresses both difficulties on that embedding by sampling non-template Findings subsets and excluding exact-match batch false negatives.

Our contributions are:
\begin{itemize}
    \item We propose \method, training one study embedding on full-report views and partial reports without LLM-extracted items or extra inference modules.
    \item We introduce \partalign, pairing frequency-based template filtering with label-free exact-text false-negative exclusion for single- and multi-sentence queries.
    \item Across full, reordered, and partial-report retrieval, \method achieves the highest recall among MR-RATE-trained models, with partial-report targets driving the single-sentence gain.
\end{itemize}

\section{Related Work}
\label{sec:related}

\paragraph{Language-image training in radiology.}
Contrastive training on image-report pairs began with chest radiographs \citep{zhang2022convirt,huang2021gloria,tiu2022chexzero,boecking2022biovil} and now covers volumetric CT and brain MRI \citep{hamamci2026ctrate,blankemeier2026merlin,zhang2025velvetmed,lyu2026prima}, alongside vision-only self-supervised neuroimaging encoders \citep{kondepudi2026neurovfm}.
\hlip \citep{zhao2026hlip} encodes uncurated 3D studies with a vision transformer (ViT) \citep{dosovitskiy2021vit} attending within and across scans and two DINO.txt-style heads \citep{jose2025dinotxt}, supervising its Report head with one fixed Findings text.
\icl \citep{lyu2026itemizedclip} adds item-conditioned cross-attention over LLM-extracted items, whereas \method keeps single-vector dot-product inference and draws sentence supervision directly from the report~text.

\begin{figure*}[t]
\centering
\includegraphics[width=\textwidth]{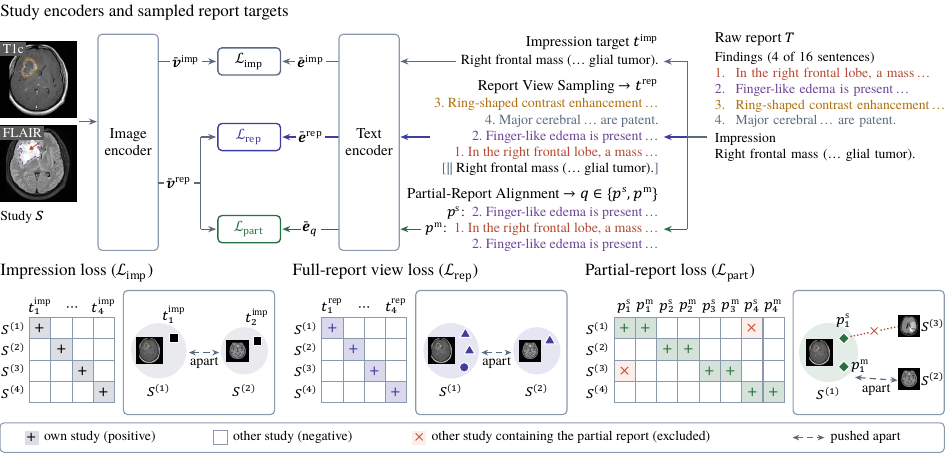}
\caption{Training of \method. Top, one training step aligns the Impression head with an Impression statement and the Report head with a full-report view (optionally appending Impression, [$\Vert\,\dots$]) and two partial reports. Bottom, batch positives, negatives, and schematic embeddings for each loss. For $\Lrep$, triangles denote Findings-only views and the circle denotes an F+I view.}
\label{fig:method}
\end{figure*}

\paragraph{Using the structure of reports.}
One line of work aligns report parts with image regions or across sentences, including region-word alignment \citep{huang2021gloria,wang2022mgca}, multi-sentence positives \citep{seibold2022breaking}, section-to-layer alignment \citep{liu2025imitate}, and organ-level CT alignment \citep{shui2025fvlm,you2026okact}.
Another extracts clinical entities or injects medical knowledge \citep{chen2022arl,wu2023medklip,zhang2023kad,luo2024devide,li2024mlip}.
Hierarchical text encoders instead compose sentences into a document embedding \citep{yang2016han,zhang2019hibert,pappagari2019hierarchical,wu2021hitransformer}.
These methods add an alignment module, an extraction step, or a hierarchical text encoder.
\method instead supervises one dual encoder through sampled full-report and partial-report views.

\paragraph{Partial texts and false negatives.}
Two chest-radiograph methods vary the report text during training: ConVIRT \citep{zhang2022convirt} pairs an image with one sampled sentence, and BioViL \citep{boecking2022biovil} shuffles sentences within a section.
\method trains one study embedding on full and partial reports together while filtering recurring normal-anatomy templates.
\citet{xiao2025flair} align sampled sub-captions through text-conditioned pooling, whereas \partalign aligns partial reports directly with one unconditioned study embedding.
Contrastive learning also suffers when a negative shares positive content \citep{chuang2020debiased,huynh2022fnc,boecking2022biovil}.
Supervised contrastive learning pulls labeled positives together \citep{khosla2020supcon}, and medical image models soften negatives with extracted labels or report-similarity models \citep{wang2022medclip,ko2025clinic,ketabi2026mseacl}.
\partalign instead excludes batch negatives whose normalized reports contain every sentence of the partial report, preserving negation and laterality without labels or an auxiliary model.

\section{Method}
\label{sec:method}

\subsection{Overview}
\label{sec:overview}

Let $S=\{X_m\}_{m=1}^{M}$ be a brain MRI study with $M$ scans of different sequences and planes, and let $T=(F,I)$ be its released report.
The Findings $F=(f_1,\dots,f_{n_F})$ are a sequence of sentences, and the Impression $I=(g_1,\dots,g_{n_I})$ is a short list of statements.
A 3D ViT encodes all scans of a study into two unit-length embeddings, $\nrm{\bm v}^{\mathrm{imp}}$ from the Impression head and $\nrm{\bm v}^{\mathrm{rep}}$ from the Report head.
One text encoder maps each target text $t^{h}$ to a unit-length embedding $\nrm{\bm e}^{h}$.
The Impression head is aligned with $t^{\mathrm{imp}}$, one statement drawn uniformly from $I$ and prefixed with ``This study shows:''.
The Report head is aligned with $t^{\mathrm{rep}}$, which in \hlip is $F$ in original order prefixed with ``This study looks like:''.
We adopt the encoders, heads, and Impression target of \hlip.

Each head $h\in\{\mathrm{imp},\mathrm{rep}\}$ is trained with the symmetric contrastive loss of CLIP \citep{radford2021clip}.
For a global batch of $B$ studies $S^{(1)},\dots,S^{(B)}$, let $\nrm{\bm e}^{h}_i$ and $\nrm{\bm v}^{h}_j$ be the head-$h$ text and image embeddings of studies $i$ and $j$, and let $s^{h}_{ij}=\langle\nrm{\bm e}^{h}_i,\nrm{\bm v}^{h}_j\rangle/\tau_h$ with learnable temperature $\tau_h$ (initialized at 0.07 and clipped to $[0.01, 1]$):
\begin{equation}
    \mathcal{L}_{h} = -\frac{1}{2B}\sum_{i=1}^{B}\Bigl[
    \log\frac{e^{s^{h}_{ii}}}{\sum_{j=1}^{B} e^{s^{h}_{ij}}}
    + \log\frac{e^{s^{h}_{ii}}}{\sum_{j=1}^{B} e^{s^{h}_{ji}}}
    \Bigr].
\label{eq:clip}
\end{equation}

\method changes the texts supervising the Report head (\cref{fig:method}).
\multisec replaces the fixed target with a random prompt-free full-report view, and \partalign adds a partial-report alignment loss.

\subsection{\multisec}
\label{sec:multisec}

A fixed report target ties a study to one sentence order and omits Impression.
At every step, we drop \hlip's report prefix (``This study looks like:''), which is unnecessary for direct report retrieval, and draw a new full-report view.
We split $F$ into sentences and keep any colon-ending header with the next sentence.
Impression follows Findings with probability 0.3 (F+I), and otherwise the view holds Findings alone.
Findings sentences are permuted with probability 0.5, and any appended Impression statements are permuted independently with probability 0.5.

\subsection{\partalign}
\label{sec:partial}

Full-report views always describe the whole study, so the Report head still never has to identify a study from part of its report.
\partalign trains this ability in the same embedding.

\paragraph{Partial reports.}
Many Findings sentences state normal anatomy and recur across studies, so they identify no study.
We call a Findings sentence a template if it occurs in at least 1\% of training reports after normalization (lowercase, single spaces, and no trailing period).
At every step, each study with at least one non-template Findings sentence draws up to two partial reports.
The single-sentence partial report $p^{\mathrm{s}}$ is one non-template Findings sentence chosen uniformly at random.
When $n_F \ge 2$, the multi-sentence partial report $p^{\mathrm{m}}$ adds $r = \min(u, n_F - 1)$ other Findings sentences to $p^{\mathrm{s}}$ (templates allowed) for $u$ drawn uniformly from $\{1,2,3\}$, keeping report order or permuting with probability 0.5.
Studies with only template sentences contribute no partial~reports.

\paragraph{Loss.}
Let $q$ be a partial report of study $i$ with text embedding $\nrm{\bm e}_q$, and let $s_{qj}=\langle\nrm{\bm e}_q,\nrm{\bm v}^{\mathrm{rep}}_j\rangle/\tau_{\mathrm{part}}$ be its score for study $j$ with learnable temperature $\tau_{\mathrm{part}}$, initialized and clipped like $\tau_h$.
Because a partial report can also hold for another study in the batch, treating that study as a negative would push it away from text that describes it.
We therefore define $N(q)\subseteq\{1,\dots,B\}\setminus\{i\}$ by excluding every study whose normalized report ($F$ and $I$) contains every sentence of $q$.
Requiring all sentences retains true negatives that share only a template sentence with $p^{\mathrm{m}}$, though exact matching does not detect paraphrases or partial overlaps.
The loss for $q$ is
\begin{equation}
    \ell_q = -\log\frac{e^{s_{qi}}}{e^{s_{qi}} + \sum_{j \in N(q)} e^{s_{qj}}}.
    \label{eq:part}
\end{equation}
$\Lpart$ averages $\ell_q$ over all sampled partial reports in the global batch, computed unidirectionally from partial report to study to match partial-query retrieval without penalizing a study's other findings.

\subsection{Objective and Inference}
\label{sec:inference}

The training objective is
\begin{equation}
    \mathcal{L} = 0.5\,\Limp + 0.5\,\Lrep + 0.25\,\Lpart,
    \label{eq:objective-part}
\end{equation}
matching \hlip's weights on $\Limp$ and $\Lrep$, with $\tau_{\mathrm{part}}$ the only added parameter (unused at inference).
At inference, each study is encoded once from all scans and scored against text by unit-embedding dot product.
The Report head serves report-study retrieval.
The Impression head, trained solely on concise ``This study shows:'' diagnostic statements matching zero-shot prompts, serves zero-shot classification and image-to-image retrieval via the shared backbone.

\subsection{Image Augmentation and Patch Dropout}
\label{sec:mri-aug}

Reports name finding laterality, so left-right flips would contradict the text.
We apply four laterality-preserving scan perturbations (slice-axis cropping, in-plane cropping, gamma contrast jitter, and background masking) and drop 25\% of image patch tokens during training \citep{li2023flip}, isolating these steps in the ablation.

\section{Experimental Setup}
\label{sec:setup}

\paragraph{Data.}
MR-RATE \citep{forithmus2026mrrate} pairs brain and spine MRI exams with LLM-anonymized and sectioned English reports.
Following NeuroVFM \citep{kondepudi2026neurovfm}, we retain brain MRI series across \stTrainStudies{} training, \stValStudies{} validation, and \nTestQueries{} retrieval test studies (\nTestPatients{} patients) among 5{,}550 labeled test studies (one lacks Findings).

\paragraph{Models trained on MR-RATE.}
All models share the splits, training studies, and 12-layer ViT-B and BiomedBERT \citep{gu2021pubmedbert} backbones, initializing ViT-B from an ImageNet masked autoencoder \citep{he2022mae}.
\textbf{\hlip} \citep{zhao2026hlip} follows its released MR-RATE setup with a 256-token context and neither image augmentation nor patch dropout.
\textbf{\hlip + slice} adds slice attention, and \textbf{FullViT} attends across all study tokens in every layer.
\textbf{\icl} \citep{lyu2026itemizedclip} pairs its scan-name encoder with full-report abnormality items from local Qwen3.8-27B-FP8.
\textbf{\method} uses the image encoder, heads, and Impression target of \hlip.

\paragraph{Public checkpoints.}
We also evaluate eight public checkpoints without fine-tuning.
\hlip-B (ViT-B) and \hlip-L (ViT-L), with and without slice attention, were trained on private brain MRI and head CT.
Prima \citep{lyu2026prima} and public \icl were trained on private brain MRI.
BiomedCLIP \citep{zhang2023biomedclip} and ConceptCLIP \citep{nie2026conceptclip} are 2D models whose slice embeddings we average and re-normalize across all scans.

\paragraph{Training.}
\method uses a 512-token context for full reports (truncating \stReportOverFiveTwelvePct\% of training reports) and caps partial reports at 256 tokens.
The 1\% template threshold marks 182 MR-RATE Findings sentences, and 0.1\% of training studies contain only templates.
Except for \icl, which keeps its official setup (\cref{app:public}), we train every model for 40 epochs with batch size 256, AdamW (learning rate $2\times10^{-4}$, weight decay 0.2), 2{,}400 warmup steps, and cosine decay.

\paragraph{Evaluation.}
\emph{Retrieval} measures bidirectional recall at rank $k$ (R@$k$) across all test studies.
Full-report queries use Findings and Impression (F+I), Findings-only (F) omits Impression, and reordered F+I shuffles each section over five random orders.
To give each partial query a unique R@$k$ target, each study draws at most one test-unique normalized Findings sentence (4{,}802 queries) and, for $n_F \ge 3$, one test-unique random triple in report order (4{,}059 queries).
\icl averages item scores, using Qwen3.8-27B-FP8 items from F+I or F and raw sentences for reordered and partial~queries.

\emph{Zero-shot classification} scores 68 brain labels across ten categories via \hlip's 18 ``This study shows: \dots'' templates (bare names on \icl's item head).
Each finding's area under the receiver operating characteristic curve (AUC) is computed within positive studies of its category and averaged across the \nEligAll{} findings with at least five positive and five negative patients.
\emph{Image-to-image retrieval} averages normalized discounted cumulative gain at rank 10 (nDCG@10) across other patients over positive queries across those \nEligAll{} findings, where gain for finding $c$ is label-set Jaccard overlap if the candidate has $c$ and zero otherwise.
Metrics use a 0--100 scale at the best validation R@1 checkpoint over epochs 30--40 (\cref{app:aug,app:public}).

\section{Results}
\label{sec:results}

\subsection{Retrieval from Full Reports}
\label{sec:mrrate}

\begin{table}[t]
\centering
\footnotesize
\renewcommand{\arraystretch}{0.95}
\setlength{\tabcolsep}{2.5pt}
\begin{tabularx}{\columnwidth}{l*{6}{N}}
\toprule
 & \multicolumn{3}{c}{Report$\to$Image} & \multicolumn{3}{c}{Image$\to$Report} \\
\cmidrule(lr){2-4} \cmidrule(lr){5-7}
Method & \hd{R@1} & \hd{R@5} & \hd{R@10} & \hd{R@1} & \hd{R@5} & \hd{R@10} \\
\midrule
\multicolumn{7}{@{}l}{\emph{(a) Public checkpoints (not trained on MR-RATE)}} \\
\enspace BiomedCLIP & \pmBiomedCLIPRone & \pmBiomedCLIPRfive & \pmBiomedCLIPRten & \pmBiomedCLIPItor & \pmBiomedCLIPItorRfive & \pmBiomedCLIPItorRten \\
\enspace ConceptCLIP & \pmConceptCLIPRone & \pmConceptCLIPRfive & \pmConceptCLIPRten & \pmConceptCLIPItor & \pmConceptCLIPItorRfive & \pmConceptCLIPItorRten \\
\enspace Prima & \pmPrimaRone & \pmPrimaRfive & \pmPrimaRten & \pmPrimaItor & \pmPrimaItorRfive & \pmPrimaItorRten \\
\enspace \hlip-B & \pmHLIPpubBscanRone & \pmHLIPpubBscanRfive & \pmHLIPpubBscanRten & \pmHLIPpubBscanItor & \pmHLIPpubBscanItorRfive & \pmHLIPpubBscanItorRten \\
\enspace \hlip-B + slice & \pmHLIPpubBRone & \ul{\pmHLIPpubBRfive} & \ul{\pmHLIPpubBRten} & \pmHLIPpubBItor & \pmHLIPpubBItorRfive & \pmHLIPpubBItorRten \\
\enspace \hlip-L & \ul{\pmHLIPpubLscanRone} & \pmHLIPpubLscanRfive & \pmHLIPpubLscanRten & \textbf{\pmHLIPpubLscanItor} & \ul{\pmHLIPpubLscanItorRfive} & \ul{\pmHLIPpubLscanItorRten} \\
\enspace \hlip-L + slice & \textbf{\pmHLIPpubLRone} & \textbf{\pmHLIPpubLRfive} & \textbf{\pmHLIPpubLRten} & \ul{\pmHLIPpubLItor} & \textbf{\pmHLIPpubLItorRfive} & \textbf{\pmHLIPpubLItorRten} \\
\enspace \icl & \pmICLrelRone & \pmICLrelRfive & \pmICLrelRten & \pmICLrelItor & \pmICLrelItorRfive & \pmICLrelItorRten \\
\midrule
\multicolumn{7}{@{}l}{\emph{(b) Trained on MR-RATE}} \\
\enspace FullViT & \pmFullViTRone & \pmFullViTRfive & \pmFullViTRten & \pmFullViTItor & \pmFullViTItorRfive & \pmFullViTItorRten \\
\enspace \hlip & \ul{\pmHLIPRone} & \ul{\pmHLIPRfive} & \ul{\pmHLIPRten} & \ul{\pmHLIPItor} & \ul{\pmHLIPItorRfive} & \ul{\pmHLIPItorRten} \\
\enspace \hlip + slice & \pmHLIPsliceRone & \pmHLIPsliceRfive & \pmHLIPsliceRten & \pmHLIPsliceItor & \pmHLIPsliceItorRfive & \pmHLIPsliceItorRten \\
\enspace \icl & \pmICLRone & \pmICLRfive & \pmICLRten & \pmICLItor & \pmICLItorRfive & \pmICLItorRten \\
\oursrow \enspace \method & \textbf{\pmRCFRone} & \textbf{\pmRCFRfive} & \textbf{\pmRCFRten} & \textbf{\pmRCFItor} & \textbf{\pmRCFItorRfive} & \textbf{\pmRCFItorRten} \\
\bottomrule
\end{tabularx}
\caption{Retrieval between full reports and studies on the MR-RATE test split (\%). ``+ slice'' adds slice attention. \icl is queried with LLM-extracted report items. Best in bold, second best underlined, per column within each group.}
\label{tab:main_retrieval}
\end{table}

\begin{table*}[t]
\centering
\footnotesize
\renewcommand{\arraystretch}{0.98}
\setlength{\tabcolsep}{4pt}
\begin{tabularx}{\textwidth}{l*{8}{N}}
\toprule
 & \multicolumn{3}{c}{Report$\to$Image} & \multicolumn{3}{c}{Image$\to$Report} & \multicolumn{2}{c}{Impression head} \\
\cmidrule(lr){2-4} \cmidrule(lr){5-7} \cmidrule(lr){8-9}
Configuration & \hd{R@1} & \hd{R@5} & \hd{R@10} & \hd{R@1} & \hd{R@5} & \hd{R@10} & \hd{AUC} & \hd{nDCG@10} \\
\midrule
Base model & \pmFlatLongRone & \pmFlatLongRfive & \pmFlatLongRten & \pmFlatLongItor & \pmFlatLongItorRfive & \pmFlatLongItorRten & \pmFlatLongWGn & \pmFlatLongNDCG \\
+ 3D MRI augmentation \& patch dropout & \pmRCAugRone & \pmRCAugRfive & \pmRCAugRten & \pmRCAugItor & \pmRCAugItorRfive & \pmRCAugItorRten & \pmRCAugWGn & \ul{\pmRCAugNDCG} \\
+ \multisec & \ul{\pmRCMSRone} & \ul{\pmRCMSRfive} & \ul{\pmRCMSRten} & \ul{\pmRCMSItor} & \ul{\pmRCMSItorRfive} & \ul{\pmRCMSItorRten} & \textbf{\pmRCMSWGn} & \ul{\pmRCMSNDCG} \\
\oursrow + \partalign (\textbf{\method}) & \textbf{\pmRCFRone} & \textbf{\pmRCFRfive} & \textbf{\pmRCFRten} & \textbf{\pmRCFItor} & \textbf{\pmRCFItorRfive} & \textbf{\pmRCFItorRten} & \ul{\pmRCFWGn} & \textbf{\pmRCFNDCG} \\
\midrule
\multicolumn{9}{@{}l}{\emph{Attention variant (unranked)}} \\
\enspace \method + slice & \pmRCFSliceRone & \pmRCFSliceRfive & \pmRCFSliceRten & \pmRCFSliceItor & \pmRCFSliceItorRfive & \pmRCFSliceItorRten & \pmRCFSliceWGn & \pmRCFSliceNDCG \\
\bottomrule
\end{tabularx}
\caption{Full-report (F+I) ablation on the MR-RATE test split (recall \%, AUC and nDCG@10 on 0--100). The base model is 512-token \hlip, rows 2--4 add components cumulatively, and \multisec also drops \hlip's prompt. ``+ slice'' adds slice attention. Best in bold, second best underlined, per column within rows 1--4.}
\label{tab:ablation}
\end{table*}

\method ranks the correct study first for \pmRCFRone\% of full reports, compared with \pmHLIPRone\% for \hlip and \pmICLRone\% for \icl trained on the same studies (\cref{tab:main_retrieval}).
It also leads at R@10 (\pmRCFRten\% vs.\ \pmHLIPRten\%) and from image to report (\pmRCFItor\% vs.\ \pmHLIPItor\% R@1).
Training \icl on LLM-extracted abnormalities omits normal and negated findings that narrow candidates, leaving its recall below half of \hlip.
Alternative attention does not close this gap (\pmHLIPsliceRone\% for \hlip + slice, \pmFullViTRone\% for FullViT).
In \cref{tab:ablation}, slice attention lowers \method R@1 to \pmRCFSliceRone\% while raising nDCG@10 to \pmRCFSliceNDCG.
Public checkpoints reach at most \pmHLIPpubLRone\% R@1 (2D models near zero), mirroring the ViBMR drop (\cref{app:vibmr}) and showing that full-report retrieval depends on local style and acquisition.

\paragraph{Sources of the gain.}
In \cref{tab:ablation}, longer context, augmentation, and patch dropout provide half of the full-report R@1 gain over \hlip, and our two report-view targets provide the other half.
Extending \hlip to 512 tokens reaches \pmFlatLongRone\% R@1 by recovering truncated findings, and 3D augmentation with patch dropout raises it to \pmRCAugRone\%.
\multisec, which also drops \hlip's report prompt (\cref{app:public}), raises R@1 to \pmRCMSRone\%, and \partalign raises it to \pmRCFRone\%.
On the Impression head, augmentation and patch dropout raise nDCG@10 from \pmFlatLongNDCG{} to \pmRCAugNDCG{}, and \multisec lifts AUC from \pmRCAugWGn{} to \pmRCMSWGn.
\partalign sharpens R@1 and R@5 more than R@10 (\pmRCMSRten\% to \pmRCFRten\%) with steady Impression AUC (\pmRCFWGn) and nDCG@10 (\pmRCFNDCG).

\subsection{Retrieval from Reordered and Partial Reports}
\label{sec:properties}

Given one Findings sentence, \method ranks the correct study in the top ten for \ppRCFSoneRten\% of queries, compared with \ppHLIPSoneRten\% for \hlip and \ppICLSoneRten\% for \icl (\cref{tab:properties}).
Given three sentences, R@10 reaches \ppRCFSthreeRten\%, against \ppHLIPSthreeRten\% for \hlip and \ppICLSthreeRten\% for \icl.
Slice attention adds little on partial queries (\ppHLIPsliceSoneRten\% and \ppHLIPsliceSthreeRten\%), and public checkpoints reach at most \ppHLIPpubLSoneRten\% and \ppHLIPpubLSthreeRten\%.
Unlike other 3D models, MR-RATE \icl drops from one sentence (\ppICLSoneRten\%) to three (\ppICLSthreeRten\%) because unique single sentences skew toward abnormalities, whereas random triples include normal sentences that dilute item averaging.

\begin{table}[!t]
\centering
\footnotesize
\renewcommand{\arraystretch}{0.995}
\setlength{\tabcolsep}{2.5pt}
\begin{tabularx}{\columnwidth}{l*{5}{N}}
\toprule
 & \multicolumn{3}{c}{Full report (R@1)} & \multicolumn{2}{c}{Partial (R@10)} \\
\cmidrule(lr){2-4} \cmidrule(lr){5-6}
Method & \hd{F+I} & \hd{F} & \hd{Reord.} & \hd{1 sent.} & \hd{3 sent.} \\
\midrule
\multicolumn{6}{@{}l}{\emph{(a) Public checkpoints (not trained on MR-RATE)}} \\
\enspace BiomedCLIP & \pmBiomedCLIPRone & \pmBiomedCLIPRoneF & \ppBiomedCLIPShuf & \ppBiomedCLIPSoneRten & \ppBiomedCLIPSthreeRten \\
\enspace ConceptCLIP & \pmConceptCLIPRone & \pmConceptCLIPRoneF & \ppConceptCLIPShuf & \ppConceptCLIPSoneRten & \ppConceptCLIPSthreeRten \\
\enspace Prima & \pmPrimaRone & \pmPrimaRoneF & \ppPrimaShuf & \ppPrimaSoneRten & \ppPrimaSthreeRten \\
\enspace \hlip-B & \pmHLIPpubBscanRone & \pmHLIPpubBscanRoneF & \ppHLIPpubBscanShuf & \ppHLIPpubBscanSoneRten & \ppHLIPpubBscanSthreeRten \\
\enspace \hlip-B + slice & \pmHLIPpubBRone & \ul{\pmHLIPpubBRoneF} & \ppHLIPpubBShuf & \ppHLIPpubBSoneRten & \ppHLIPpubBSthreeRten \\
\enspace \hlip-L & \ul{\pmHLIPpubLscanRone} & \pmHLIPpubLscanRoneF & \ul{\ppHLIPpubLscanShuf} & \ppHLIPpubLscanSoneRten & \ul{\ppHLIPpubLscanSthreeRten} \\
\enspace \hlip-L + slice & \textbf{\pmHLIPpubLRone} & \textbf{\pmHLIPpubLRoneF} & \textbf{\ppHLIPpubLShuf} & \textbf{\ppHLIPpubLSoneRten} & \textbf{\ppHLIPpubLSthreeRten} \\
\enspace \icl & \pmICLrelRone & \pmICLrelRoneF & \ppICLrelShuf & \ul{\ppICLrelSoneRten} & \ppICLrelSthreeRten \\
\midrule
\multicolumn{6}{@{}l}{\emph{(b) Trained on MR-RATE}} \\
\enspace FullViT & \pmFullViTRone & \pmFullViTRoneF & \ppFullViTShuf & \ppFullViTSoneRten & \ppFullViTSthreeRten \\
\enspace \hlip & \ul{\pmHLIPRone} & \ul{\pmHLIPRoneF} & \ul{\ppHLIPShuf} & \ppHLIPSoneRten & \ppHLIPSthreeRten \\
\enspace \hlip + slice & \pmHLIPsliceRone & \pmHLIPsliceRoneF & \ppHLIPsliceShuf & \ul{\ppHLIPsliceSoneRten} & \ul{\ppHLIPsliceSthreeRten} \\
\enspace \icl & \pmICLRone & \pmICLRoneF & \ppICLShuf & \ppICLSoneRten & \ppICLSthreeRten \\
\oursrow \enspace \method & \textbf{\pmRCFRone} & \textbf{\pmRCFFoRone} & \textbf{\ppRCFShuf} & \textbf{\ppRCFSoneRten} & \textbf{\ppRCFSthreeRten} \\
\bottomrule
\end{tabularx}
\caption{Report-to-image retrieval on the MR-RATE test split (\%). F is Findings, F+I appends Impression, Reord.\ is reordered F+I, and sent.\ is sentences. \icl uses LLM-extracted items for F and F+I, and raw sentences otherwise. ``+ slice'' adds slice attention. Best in bold, second best underlined, per column within each group.}
\label{tab:properties}
\end{table}

Higher full-report recall does not by itself produce this sentence-level gain (\cref{tab:ablation_queries}).
From the 512-token base model to \multisec, full-report R@1 rises from \pmFlatLongRone\% to \pmRCMSRone\%, whereas single-sentence R@10 moves from \ppFlatLongSoneRten\% to \ppRCMSSoneRten\% because a few dominant findings still separate full reports.
Adding \partalign raises single-sentence R@10 to \ppRCFSoneRten\% and three-sentence R@10 from \ppRCMSSthreeRten\% to \ppRCFSthreeRten\%.
Partial-report supervision thus drives the sentence-level retrieval~gain.

\begin{table*}[t]
\centering
\footnotesize
\renewcommand{\arraystretch}{0.98}
\setlength{\tabcolsep}{4pt}
\begin{tabularx}{\textwidth}{l*{7}{N}}
\toprule
 & \multicolumn{3}{c}{Full report (R@1)} & \multicolumn{2}{c}{Partial (R@10)} & \multicolumn{2}{c}{Length (R@1)} \\
\cmidrule(lr){2-4} \cmidrule(lr){5-6} \cmidrule(lr){7-8}
Configuration & \hd{F+I} & \hd{F} & \hd{Reord.} & \hd{1 sent.} & \hd{3 sent.} & \hd{$\le$128} & \hd{$>$384} \\
\midrule
Base model & \pmFlatLongRone & \pmFlatLongFoRone & \ppFlatLongShuf & \ppFlatLongSoneRten & \ppFlatLongSthreeRten & \sgFlatLongTokA & \sgFlatLongTokD \\
+ 3D MRI augmentation \& patch dropout & \pmRCAugRone & \pmRCAugFoRone & \ppRCAugShuf & \ppRCAugSoneRten & \ppRCAugSthreeRten & \sgRCAugTokA & \sgRCAugTokD \\
+ \multisec & \ul{\pmRCMSRone} & \ul{\pmRCMSFoRone} & \ul{\ppRCMSShuf} & \ul{\ppRCMSSoneRten} & \ul{\ppRCMSSthreeRten} & \textbf{\sgRCMSTokA} & \ul{\sgRCMSTokD} \\
\oursrow + \partalign (\textbf{\method}) & \textbf{\pmRCFRone} & \textbf{\pmRCFFoRone} & \textbf{\ppRCFShuf} & \textbf{\ppRCFSoneRten} & \textbf{\ppRCFSthreeRten} & \ul{\sgRCFTokA} & \textbf{\sgRCFTokD} \\
\midrule
\multicolumn{8}{@{}l}{\emph{Attention variant (unranked)}} \\
\enspace \method + slice & \pmRCFSliceRone & \pmRCFSliceFoRone & \ppRCFSliceShuf & \ppRCFSliceSoneRten & \ppRCFSliceSthreeRten & \sgRCFSliceTokA & \sgRCFSliceTokD \\
\bottomrule
\end{tabularx}
\caption{Report-to-image ablation by query format and report length (tokens) on the MR-RATE test split (\%). F is Findings, F+I appends Impression, Reord.\ is reordered F+I, and sent.\ is sentences. Cumulative rows 2--4 build on 512-token \hlip. ``+ slice'' adds slice attention. Best in bold, second best underlined, per column within rows 1--4.}
\label{tab:ablation_queries}
\end{table*}

\begin{figure*}[t]
\centering
\includegraphics[width=\textwidth]{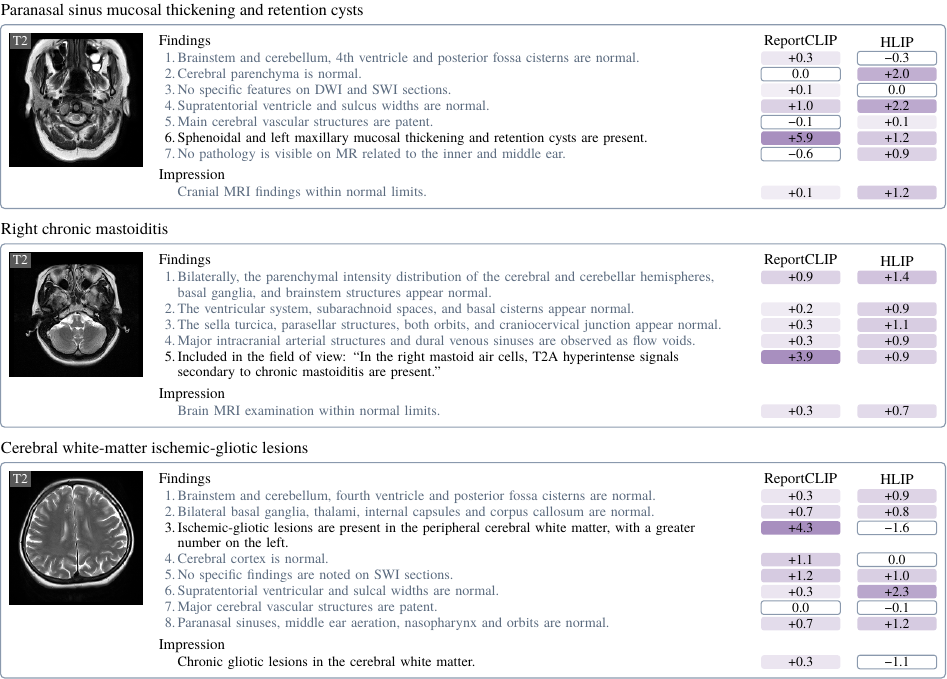}
\caption{Sentence-level Shapley values in three MR-RATE test studies (T2-weighted axial slices) for \method and \hlip. Values are divided by the mean absolute value per column. Darker cells mark larger positive values, white cells mark zero or negative values, and gray text marks normal or negated sentences.}
\label{fig:cases}
\end{figure*}

\method is also stable when full-report sentences are reordered (\cref{tab:properties}).
Reordering lowers R@1 from \pmHLIPRone\% to \ppHLIPShuf\% for \hlip while leaving \method at \ppRCFShuf\%, whereas \icl's drop from \pmICLRone\% to \ppICLShuf\% reflects switching from LLM items to raw sentences.
In \cref{tab:ablation_queries}, 3D augmentation and patch dropout retain order stability (\pmRCAugRone\% to \ppRCAugShuf\%), while \multisec closes the remaining gap (\pmRCMSRone\% to \ppRCMSShuf\%) and lifts F and F+I R@1 by 2.5~points.
Findings-only R@1 stays within 0.6~points of F+I across MR-RATE models once 256-token truncation is removed.

\subsection{Sentences That Drive Retrieval}
\label{sec:attribution}

We attribute retrieval to individual sentences via exact Shapley values \citep{shapley1953value} on the log-probability of retrieving the matching study (\cref{app:attribution}).

In \cref{fig:cases}, \method assigns its largest value to the abnormality sentence, whereas \hlip peaks on normal anatomy.
Across 527 studies, however, positive values on abnormal Findings average 29.7\% of total absolute value for \method versus 28.7\% for \hlip.
In full reports, abnormal Findings share credit with Impression while normal and negated sentences narrow candidates.
\partalign thus strengthens standalone sentence queries without losing normal context.

\subsection{Zero-Shot Classification and Image-to-Image Retrieval}
\label{sec:zeroshot}

\begin{table*}[t]
\centering
\fontsize{8}{9.4}\selectfont
\renewcommand{\arraystretch}{0.95}
\setlength{\tabcolsep}{2.8pt}
\begin{tabularx}{\textwidth}{@{}c@{\hspace{2pt}}l*{11}{N}}
\toprule
\multicolumn{2}{@{}l}{Category} & \hd{\makecell{Hem./\\Trauma}} & \hd{Vascular} & \hd{Ischemic} & \hd{\makecell{Infl./\\Infec.}} & \hd{Cysts} & \hd{Tumors} & \hd{\makecell{Con-\\genital}} & \hd{\makecell{Mass/\\Edema}} & \hd{\makecell{Atrophy/\\CSF}} & \hd{\makecell{Post-\\op}} & \hd{Overall} \\
\midrule
\multicolumn{2}{@{}l}{\# findings} & \hd{\nEligHem} & \hd{\nEligVasc} & \hd{\nEligIsch} & \hd{\nEligInfl} & \hd{\nEligCyst} & \hd{\nEligTum} & \hd{\nEligCong} & \hd{\nEligMass} & \hd{\nEligAtr} & \hd{\nEligPost} & \hd{\nEligAll} \\
\midrule
 & \multicolumn{12}{@{}l}{\emph{(a) Public checkpoints (not trained on MR-RATE)}} \\
 & \enspace BiomedCLIP & \catNatBiomedCLIPHem & \catNatBiomedCLIPVasc & \catNatBiomedCLIPIsch & \catNatBiomedCLIPInfl & \catNatBiomedCLIPCyst & \catNatBiomedCLIPTum & \catNatBiomedCLIPCong & \catNatBiomedCLIPMass & \catNatBiomedCLIPAtr & \catNatBiomedCLIPPost & \catNatBiomedCLIPAll \\
 & \enspace ConceptCLIP & \catNatConceptCLIPHem & \catNatConceptCLIPVasc & \catNatConceptCLIPIsch & \catNatConceptCLIPInfl & \catNatConceptCLIPCyst & \catNatConceptCLIPTum & \catNatConceptCLIPCong & \catNatConceptCLIPMass & \catNatConceptCLIPAtr & \catNatConceptCLIPPost & \catNatConceptCLIPAll \\
 & \enspace Prima & \catNatPrimaHem & \catNatPrimaVasc & \catNatPrimaIsch & \catNatPrimaInfl & \catNatPrimaCyst & \catNatPrimaTum & \catNatPrimaCong & \catNatPrimaMass & \catNatPrimaAtr & \catNatPrimaPost & \catNatPrimaAll \\
 & \enspace \hlip-B & \catNatHLIPpubBscanHem & \catNatHLIPpubBscanVasc & \catNatHLIPpubBscanIsch & \catNatHLIPpubBscanInfl & \textbf{\catNatHLIPpubBscanCyst} & \ul{\catNatHLIPpubBscanTum} & \textbf{\catNatHLIPpubBscanCong} & \catNatHLIPpubBscanMass & \ul{\catNatHLIPpubBscanAtr} & \catNatHLIPpubBscanPost & \ul{\catNatHLIPpubBscanAll} \\
 & \enspace \hlip-B + slice & \catNatHLIPpubBHem & \catNatHLIPpubBVasc & \catNatHLIPpubBIsch & \ul{\catNatHLIPpubBInfl} & \catNatHLIPpubBCyst & \catNatHLIPpubBTum & \ul{\catNatHLIPpubBCong} & \catNatHLIPpubBMass & \textbf{\catNatHLIPpubBAtr} & \catNatHLIPpubBPost & \catNatHLIPpubBAll \\
 & \enspace \hlip-L & \textbf{\catNatHLIPpubLscanHem} & \ul{\catNatHLIPpubLscanVasc} & \ul{\catNatHLIPpubLscanIsch} & \catNatHLIPpubLscanInfl & \ul{\catNatHLIPpubLscanCyst} & \catNatHLIPpubLscanTum & \textbf{\catNatHLIPpubLscanCong} & \textbf{\catNatHLIPpubLscanMass} & \catNatHLIPpubLscanAtr & \ul{\catNatHLIPpubLscanPost} & \textbf{\catNatHLIPpubLscanAll} \\
 & \enspace \hlip-L + slice & \ul{\catNatHLIPpubLHem} & \textbf{\catNatHLIPpubLVasc} & \textbf{\catNatHLIPpubLIsch} & \textbf{\catNatHLIPpubLInfl} & \catNatHLIPpubLCyst & \catNatHLIPpubLTum & \catNatHLIPpubLCong & \ul{\catNatHLIPpubLMass} & \catNatHLIPpubLAtr & \textbf{\catNatHLIPpubLPost} & \textbf{\catNatHLIPpubLAll} \\
 & \enspace \icl & \catNatICLrelHem & \catNatICLrelVasc & \catNatICLrelIsch & \catNatICLrelInfl & \catNatICLrelCyst & \textbf{\catNatICLrelTum} & \catNatICLrelCong & \catNatICLrelMass & \catNatICLrelAtr & \catNatICLrelPost & \catNatICLrelAll \\
\cmidrule(l){2-13}
 & \multicolumn{12}{@{}l}{\emph{(b) Trained on MR-RATE}} \\
 & \enspace FullViT & \catNatFullViTHem & \catNatFullViTVasc & \catNatFullViTIsch & \catNatFullViTInfl & \catNatFullViTCyst & \catNatFullViTTum & \catNatFullViTCong & \ul{\catNatFullViTMass} & \catNatFullViTAtr & \catNatFullViTPost & \catNatFullViTAll \\
 & \enspace \hlip & \catNatHLIPHem & \ul{\catNatHLIPVasc} & \catNatHLIPIsch & \catNatHLIPInfl & \catNatHLIPCyst & \catNatHLIPTum & \ul{\catNatHLIPCong} & \catNatHLIPMass & \catNatHLIPAtr & \ul{\catNatHLIPPost} & \catNatHLIPAll \\
 & \enspace \hlip + slice & \textbf{\catNatHLIPsliceHem} & \textbf{\catNatHLIPsliceVasc} & \ul{\catNatHLIPsliceIsch} & \catNatHLIPsliceInfl & \ul{\catNatHLIPsliceCyst} & \textbf{\catNatHLIPsliceTum} & \catNatHLIPsliceCong & \catNatHLIPsliceMass & \ul{\catNatHLIPsliceAtr} & \catNatHLIPslicePost & \ul{\catNatHLIPsliceAll} \\
 & \enspace \icl & \catNatICLHem & \ul{\catNatICLVasc} & \catNatICLIsch & \ul{\catNatICLInfl} & \catNatICLCyst & \catNatICLTum & \catNatICLCong & \catNatICLMass & \catNatICLAtr & \catNatICLPost & \catNatICLAll \\
\oursrow \cellcolor{white}\rotlab{14}{\scriptsize Zero-shot AUC} & \enspace \method & \ul{\catNatRCFHem} & \catNatRCFVasc & \textbf{\catNatRCFIsch} & \textbf{\catNatRCFInfl} & \textbf{\catNatRCFCyst} & \ul{\catNatRCFTum} & \textbf{\catNatRCFCong} & \textbf{\catNatRCFMass} & \textbf{\catNatRCFAtr} & \textbf{\catNatRCFPost} & \textbf{\catNatRCFAll} \\
\midrule
 & \multicolumn{12}{@{}l}{\emph{(a) Public checkpoints (not trained on MR-RATE)}} \\
 & \enspace BiomedCLIP & \catNdcgBiomedCLIPHem & \catNdcgBiomedCLIPVasc & \catNdcgBiomedCLIPIsch & \catNdcgBiomedCLIPInfl & \catNdcgBiomedCLIPCyst & \catNdcgBiomedCLIPTum & \catNdcgBiomedCLIPCong & \catNdcgBiomedCLIPMass & \catNdcgBiomedCLIPAtr & \catNdcgBiomedCLIPPost & \catNdcgBiomedCLIPAll \\
 & \enspace ConceptCLIP & \catNdcgConceptCLIPHem & \catNdcgConceptCLIPVasc & \catNdcgConceptCLIPIsch & \catNdcgConceptCLIPInfl & \catNdcgConceptCLIPCyst & \catNdcgConceptCLIPTum & \catNdcgConceptCLIPCong & \catNdcgConceptCLIPMass & \catNdcgConceptCLIPAtr & \catNdcgConceptCLIPPost & \catNdcgConceptCLIPAll \\
 & \enspace Prima & \catNdcgPrimaHem & \catNdcgPrimaVasc & \catNdcgPrimaIsch & \catNdcgPrimaInfl & \catNdcgPrimaCyst & \catNdcgPrimaTum & \catNdcgPrimaCong & \catNdcgPrimaMass & \catNdcgPrimaAtr & \catNdcgPrimaPost & \catNdcgPrimaAll \\
 & \enspace \hlip-B & \textbf{\catNdcgHLIPpubBscanHem} & \ul{\catNdcgHLIPpubBscanVasc} & \textbf{\catNdcgHLIPpubBscanIsch} & \catNdcgHLIPpubBscanInfl & \ul{\catNdcgHLIPpubBscanCyst} & \catNdcgHLIPpubBscanTum & \textbf{\catNdcgHLIPpubBscanCong} & \catNdcgHLIPpubBscanMass & \catNdcgHLIPpubBscanAtr & \ul{\catNdcgHLIPpubBscanPost} & \ul{\catNdcgHLIPpubBscanAll} \\
 & \enspace \hlip-B + slice & \ul{\catNdcgHLIPpubBHem} & \catNdcgHLIPpubBVasc & \catNdcgHLIPpubBIsch & \catNdcgHLIPpubBInfl & \catNdcgHLIPpubBCyst & \ul{\catNdcgHLIPpubBTum} & \catNdcgHLIPpubBCong & \ul{\catNdcgHLIPpubBMass} & \catNdcgHLIPpubBAtr & \catNdcgHLIPpubBPost & \catNdcgHLIPpubBAll \\
 & \enspace \hlip-L & \catNdcgHLIPpubLscanHem & \catNdcgHLIPpubLscanVasc & \catNdcgHLIPpubLscanIsch & \textbf{\catNdcgHLIPpubLscanInfl} & \catNdcgHLIPpubLscanCyst & \textbf{\catNdcgHLIPpubLscanTum} & \textbf{\catNdcgHLIPpubLscanCong} & \textbf{\catNdcgHLIPpubLscanMass} & \textbf{\catNdcgHLIPpubLscanAtr} & \textbf{\catNdcgHLIPpubLscanPost} & \textbf{\catNdcgHLIPpubLscanAll} \\
 & \enspace \hlip-L + slice & \catNdcgHLIPpubLHem & \textbf{\catNdcgHLIPpubLVasc} & \ul{\catNdcgHLIPpubLIsch} & \ul{\catNdcgHLIPpubLInfl} & \textbf{\catNdcgHLIPpubLCyst} & \ul{\catNdcgHLIPpubLTum} & \ul{\catNdcgHLIPpubLCong} & \catNdcgHLIPpubLMass & \ul{\catNdcgHLIPpubLAtr} & \catNdcgHLIPpubLPost & \ul{\catNdcgHLIPpubLAll} \\
 & \enspace \icl & \catNdcgICLrelHem & \catNdcgICLrelVasc & \catNdcgICLrelIsch & \catNdcgICLrelInfl & \catNdcgICLrelCyst & \catNdcgICLrelTum & \catNdcgICLrelCong & \catNdcgICLrelMass & \catNdcgICLrelAtr & \catNdcgICLrelPost & \catNdcgICLrelAll \\
\cmidrule(l){2-13}
 & \multicolumn{12}{@{}l}{\emph{(b) Trained on MR-RATE}} \\
 & \enspace FullViT & \catNdcgFullViTHem & \catNdcgFullViTVasc & \catNdcgFullViTIsch & \catNdcgFullViTInfl & \catNdcgFullViTCyst & \catNdcgFullViTTum & \catNdcgFullViTCong & \catNdcgFullViTMass & \catNdcgFullViTAtr & \catNdcgFullViTPost & \catNdcgFullViTAll \\
 & \enspace \hlip & \ul{\catNdcgHLIPHem} & \catNdcgHLIPVasc & \ul{\catNdcgHLIPIsch} & \catNdcgHLIPInfl & \textbf{\catNdcgHLIPCyst} & \ul{\catNdcgHLIPTum} & \ul{\catNdcgHLIPCong} & \textbf{\catNdcgHLIPMass} & \ul{\catNdcgHLIPAtr} & \ul{\catNdcgHLIPPost} & \ul{\catNdcgHLIPAll} \\
 & \enspace \hlip + slice & \catNdcgHLIPsliceHem & \catNdcgHLIPsliceVasc & \catNdcgHLIPsliceIsch & \ul{\catNdcgHLIPsliceInfl} & \catNdcgHLIPsliceCyst & \catNdcgHLIPsliceTum & \catNdcgHLIPsliceCong & \ul{\catNdcgHLIPsliceMass} & \catNdcgHLIPsliceAtr & \catNdcgHLIPslicePost & \catNdcgHLIPsliceAll \\
 & \enspace \icl & \catNdcgICLHem & \ul{\catNdcgICLVasc} & \catNdcgICLIsch & \catNdcgICLInfl & \catNdcgICLCyst & \catNdcgICLTum & \catNdcgICLCong & \catNdcgICLMass & \catNdcgICLAtr & \catNdcgICLPost & \catNdcgICLAll \\
\oursrow \cellcolor{white}\rotlab{14}{\scriptsize Image-to-image nDCG@10} & \enspace \method & \textbf{\catNdcgRCFHem} & \textbf{\catNdcgRCFVasc} & \textbf{\catNdcgRCFIsch} & \textbf{\catNdcgRCFInfl} & \ul{\catNdcgRCFCyst} & \textbf{\catNdcgRCFTum} & \textbf{\catNdcgRCFCong} & \textbf{\catNdcgRCFMass} & \textbf{\catNdcgRCFAtr} & \textbf{\catNdcgRCFPost} & \textbf{\catNdcgRCFAll} \\
\bottomrule
\end{tabularx}
\caption{Zero-shot AUC and image-to-image nDCG@10 by clinical category on the MR-RATE test split (0--100 scale, where CSF denotes cerebrospinal fluid). Finding AUC is computed within positive studies of its category. ``+ slice'' adds slice attention. Best in bold, second best underlined, per column within each group.}
\label{tab:zs_categories}
\end{table*}

\begin{table}[!t]
\centering
\fontsize{8}{9.4}\selectfont
\renewcommand{\arraystretch}{0.95}
\setlength{\tabcolsep}{1.5pt}
\begin{tabularx}{\columnwidth}{@{}l*{8}{N}@{}}
\toprule
 & \multicolumn{4}{c}{Report length (tokens)} & \multicolumn{4}{c}{Scans per study} \\
\cmidrule(lr){2-5} \cmidrule(lr){6-9}
Method & \hd{$\le$128} & \hd{\makecell{129--\\256}} & \hd{\makecell{257--\\384}} & \hd{$>$384} & \hd{1--2} & \hd{3--4} & \hd{5--6} & \hd{$\ge$7} \\
\# queries & \hd{\scriptsize\nBinTokA} & \hd{\scriptsize\nBinTokB} & \hd{\scriptsize\nBinTokC} & \hd{\scriptsize\nBinTokD} & \hd{\scriptsize\nBinScanA} & \hd{\scriptsize\nBinScanB} & \hd{\scriptsize\nBinScanC} & \hd{\scriptsize\nBinScanD} \\
\midrule
\multicolumn{9}{@{}l}{\emph{(a) Public checkpoints (not trained on MR-RATE)}} \\
\hspace{2pt}BiomedCLIP & \sgBiomedCLIPTokA & \sgBiomedCLIPTokB & \sgBiomedCLIPTokC & \sgBiomedCLIPTokD & \sgBiomedCLIPScanA & \sgBiomedCLIPScanB & \sgBiomedCLIPScanC & \sgBiomedCLIPScanD \\
\hspace{2pt}ConceptCLIP & \sgConceptCLIPTokA & \sgConceptCLIPTokB & \sgConceptCLIPTokC & \sgConceptCLIPTokD & \ul{\sgConceptCLIPScanA} & \sgConceptCLIPScanB & \sgConceptCLIPScanC & \sgConceptCLIPScanD \\
\hspace{2pt}Prima & \sgPrimaTokA & \sgPrimaTokB & \sgPrimaTokC & \sgPrimaTokD & \sgPrimaScanA & \sgPrimaScanB & \sgPrimaScanC & \sgPrimaScanD \\
\hspace{2pt}\hlip-B & \sgHLIPpubBscanTokA & \ul{\sgHLIPpubBscanTokB} & \sgHLIPpubBscanTokC & \sgHLIPpubBscanTokD & \textbf{\sgHLIPpubBscanScanA} & \sgHLIPpubBscanScanB & \sgHLIPpubBscanScanC & \sgHLIPpubBscanScanD \\
\hspace{2pt}\hlip-B + slice & \ul{\sgHLIPpubBTokA} & \ul{\sgHLIPpubBTokB} & \ul{\sgHLIPpubBTokC} & \sgHLIPpubBTokD & \textbf{\sgHLIPpubBScanA} & \sgHLIPpubBScanB & \sgHLIPpubBScanC & \sgHLIPpubBScanD \\
\hspace{2pt}\hlip-L & \sgHLIPpubLscanTokA & \textbf{\sgHLIPpubLscanTokB} & \sgHLIPpubLscanTokC & \textbf{\sgHLIPpubLscanTokD} & \ul{\sgHLIPpubLscanScanA} & \ul{\sgHLIPpubLscanScanB} & \ul{\sgHLIPpubLscanScanC} & \ul{\sgHLIPpubLscanScanD} \\
\hspace{2pt}\hlip-L + slice & \textbf{\sgHLIPpubLTokA} & \textbf{\sgHLIPpubLTokB} & \textbf{\sgHLIPpubLTokC} & \sgHLIPpubLTokD & \ul{\sgHLIPpubLScanA} & \textbf{\sgHLIPpubLScanB} & \textbf{\sgHLIPpubLScanC} & \textbf{\sgHLIPpubLScanD} \\
\hspace{2pt}\icl & \sgICLrelTokA & \sgICLrelTokB & \sgICLrelTokC & \ul{\sgICLrelTokD} & \sgICLrelScanA & \sgICLrelScanB & \sgICLrelScanC & \sgICLrelScanD \\
\midrule
\multicolumn{9}{@{}l}{\emph{(b) Trained on MR-RATE}} \\
\hspace{2pt}FullViT & \sgFullViTTokA & \sgFullViTTokB & \sgFullViTTokC & \sgFullViTTokD & \textbf{\sgFullViTScanA} & \sgFullViTScanB & \sgFullViTScanC & \sgFullViTScanD \\
\hspace{2pt}\hlip & \ul{\sgHLIPTokA} & \ul{\sgHLIPTokB} & \ul{\sgHLIPTokC} & \sgHLIPTokD & \sgHLIPScanA & \sgHLIPScanB & \ul{\sgHLIPScanC} & \ul{\sgHLIPScanD} \\
\hspace{2pt}\hlip + slice & \sgHLIPsliceTokA & \sgHLIPsliceTokB & \sgHLIPsliceTokC & \ul{\sgHLIPsliceTokD} & \ul{\sgHLIPsliceScanA} & \ul{\sgHLIPsliceScanB} & \sgHLIPsliceScanC & \sgHLIPsliceScanD \\
\hspace{2pt}\icl & \sgICLTokA & \sgICLTokB & \sgICLTokC & \sgICLTokD & \sgICLScanA & \sgICLScanB & \sgICLScanC & \sgICLScanD \\
\oursrow \hspace{2pt}\method & \textbf{\sgRCFTokA} & \textbf{\sgRCFTokB} & \textbf{\sgRCFTokC} & \textbf{\sgRCFTokD} & \textbf{\sgRCFScanA} & \textbf{\sgRCFScanB} & \textbf{\sgRCFScanC} & \textbf{\sgRCFScanD} \\
\bottomrule
\end{tabularx}
\caption{Report-to-image R@1 (\%) on the MR-RATE test split by report length and by number of scans. ``+ slice'' adds slice attention. Best in bold, second best underlined, per column within each group.}
\label{tab:subgroups}
\end{table}

Among MR-RATE models (\cref{tab:zs_categories}), \method leads overall in AUC (\catNatRCFAll{} vs.\ \catNatHLIPAll{} for \hlip, \catNatHLIPsliceAll{} for \hlip + slice, and \catNatICLAll{} for \icl) and nDCG@10 (\catNdcgRCFAll{} vs.\ \catNdcgHLIPAll{}, \catNdcgHLIPsliceAll{}, and \catNdcgICLAll{}).
It leads nine of ten categories in nDCG@10 (one tie) and seven in AUC, while \hlip + slice leads on hemorrhage/trauma, vascular, and tumors.
Public \hlip checkpoints lead overall (\catNatHLIPpubLscanAll{} AUC, \catNdcgHLIPpubLscanAll{} nDCG@10, and \catNatHLIPpubBscanAll{}/\catNdcgHLIPpubBscanAll{} for \hlip-B).
Against their \pmHLIPpubLRone\% ceiling (\cref{tab:main_retrieval}), clinical concepts transfer across hospitals whereas full-report retrieval follows local style.

\subsection{Report Length and Number of Scans}
\label{sec:diagnostics}

In \cref{tab:subgroups}, full-report R@1 rises with report length across MR-RATE models, widening \method's lead over \hlip from \sgRCFTokA\% vs.\ \sgHLIPTokA\% ($\le$128 tokens) to \sgRCFTokD\% vs.\ \sgHLIPTokD\% ($>$384 tokens).
Short reports reflect routine templated exams, whereas long reports list multiple findings truncated at 256 tokens (512-token \hlip reaches \sgFlatLongTokD\%, \cref{tab:ablation_queries}).
\partalign concentrates its full-report gain above 384 tokens (\sgRCMSTokD\% to \sgRCFTokD\%) against a $\le$128-token tradeoff (\sgRCMSTokA\% to \sgRCFTokA\%).
Across three or more scans, \method holds \sgRCFScanC\%--\sgRCFScanB\% R@1 versus \sgHLIPScanB\%--\sgHLIPScanD\% for \hlip, generalizing past its six-scan training cap (\cref{app:aug}, \nBinScanA{} studies at 1--2~scans).

\section{Conclusion}
\label{sec:conclusion}

We propose \method, which trains one brain MRI study embedding on full and partial views of its report.
Longer context, 3D regularization, and full-report views improve full-report retrieval and order stability, yet transfer weakly to single sentences.
\partalign bridges this gap with non-template Findings subsets and exact-match false-negative exclusion.
Both targets improve full-report recall, drive single-sentence gains, and preserve classification.
A single precomputed study embedding per exam can therefore serve both whole-report retrieval and single-finding case search across stored clinical studies directly from routine radiology reports.

\section*{Limitations}

Exact-text negative exclusion and frequency-based template filtering rely on surface wording, so paraphrased shared findings remain as false negatives and frequent standardized abnormalities can be filtered.
We train on one public English dataset, so retrieval drops across institutions and non-English reports remain outside this scope.
In external evaluation, one local language model both translates reports and extracts baseline items, introducing unquantified translation and extraction bias.
Partial-report queries are verbatim report sentences, leaving shorter clinician queries untested.
Encoding extra report views also increases training cost.
\method has not been validated clinically, and retrieved cases are not diagnostic evidence.

\section*{Ethical Considerations}

MR-RATE is released for non-commercial research under the CC BY-NC-SA 4.0 license, and ViBMR and the evaluated public checkpoints are used under their research terms.
The images and report text in the figures come from MR-RATE.
Its authors report approval by an ethics committee, anonymized reports, and defaced images.
ViBMR reports were translated with a local language model without sending data to an external service.
We used the data for research only and made no attempt to identify a patient.
A retrieval error could mislead a reader who takes a retrieved case for a match, so any clinical deployment would require prospective validation and independent clinician review.

\section*{Acknowledgments}

AI assistants were used for software and editing.
The authors take full responsibility for all content.

\bibliography{main}

\clearpage
\appendix
\crefalias{section}{appendix}

\section{Image Input and Augmentation}
\label{app:aug}

\paragraph{Image input.}
Each scan is resampled to $48\times224\times224$ voxels and divided into patches of $6\times16\times16$ voxels, giving 1{,}568 patch tokens per scan.
The image encoder is a 12-layer ViT-B in which layers 3, 6, 9, and 12 attend across all scans of a study and the remaining layers attend within each scan.
Two prefix tokens feed the Impression head and the Report head.
During training, scan order is shuffled. For studies with more than six scans, we sample six without replacement, and for those with fewer, we repeat scans up to six, as in \hlip.
At inference, all available scans are encoded without augmentation.

\paragraph{Augmentation.}
We apply four perturbations to each scan before intensity normalization.
\emph{Slice cropping} (probability 0.7) keeps a contiguous slab covering 0.75 to 1.0 of the non-zero slices (at least four) and resamples it to 48 slices.
Each scan is then zero-padded in-plane to a square and resized bilinearly to $256\times256$.
\emph{In-plane cropping} (probability 0.8) takes a random square crop of scale 0.80 to 1.0 from the $256\times256$ slice and resizes it to $224\times224$, and otherwise takes the central $224\times224$ crop.
\emph{Gamma contrast} (probability 0.8) maps each intensity $x$ to $x^{\gamma}$, with $\log\gamma$ drawn uniformly from $[\log 0.6, \log 1.8]$.
\emph{Background masking} (probability 0.25) zeros voxels below a random quantile in $[0.15, 0.30]$ of positive voxels.
Patch dropout removes 25\% of patch tokens and keeps both prefix tokens.
\method, \hlip, \hlip + slice, and FullViT each contain 198.1M parameters (versus 199.7M for \icl), and training uses mixed precision with gradient checkpointing.
Training \method for 40 epochs took 11.6 hours on eight shared datacenter NVIDIA GPUs.

\section{Baselines and Queries}
\label{app:public}

\paragraph{Slice attention.}
Models marked ``+ slice'' attend within each slice in layers 1, 4, 7, and 10, matching the released \hlip checkpoints.
\hlip-L + slice is the checkpoint that the \hlip release evaluates on MR-RATE.
On the validation split, slice attention changes full-report R@1 of \method by \dValSliceRone{} points, so we retain the scan-and-study attention of \hlip's MR-RATE setup.

\paragraph{Text length and prompts.}
Both \hlip and \method prefix Impression targets with ``This study shows:'', and zero-shot classification averages \hlip's 18 ``This study shows: \dots'' templates per finding.
\hlip prefixes report targets and report queries with ``This study looks like:'', and rows 1--2 of \cref{tab:ablation} retain this report prompt.
\method uses no prompt for full-report views, partial reports, or report queries (bundled with \multisec in row 3 of \cref{tab:ablation}).
BiomedCLIP uses \hlip's ``This study looks like:'' report prompt truncated at its 256-token context limit.
Prima was trained on LLM-summarized reports and, following its inference pipeline, receives full reports capped at 200 tokens, truncating \prPctOverTwoHundred\% of test reports (formatting sentences as a numbered list yields \prItemsRone\% R@1).
ConceptCLIP uses a 77-token context, truncating \ccPctOverSeventySeven\% of test reports, and reaches \ccLongRone\% R@1 when extended to 512 tokens.
Neither variant alters the ranking against models trained on MR-RATE.

\paragraph{\icl.}
Following its official code, \icl uses $8\times16\times16$ patches, initializes its scan-name encoder from the public release, and trains for 24 epochs with global batch size 64, learning rate $1.75\times10^{-4}$, weight decay 0.2, 2{,}000 warmup steps, and cosine decay, selecting the best validation checkpoint.
No other model loads weights from \hlip or \icl.

\paragraph{Labels.}
Zero-shot classification uses the 68 brain labels among the 74 NeuroVFM diagnoses defined for MR-RATE in \hlip, excluding six labels covering the spine, head and neck, orbit, and optic-spinal disease.
Retrieval evaluation uses all \nTestQueries{} test studies containing brain series and a Findings section, without label filtering.

\section{Sentence Attributions}
\label{app:attribution}

We define the value of a sentence subset as the log-probability that a query formed from those sentences in report order retrieves its own study.
This probability is computed via a softmax over report-to-image dot products divided by the Report-head temperature $\tau_{\mathrm{rep}}$ across all \nTestQueries{} test studies.
The empty subset is an empty query, which for \hlip holds only its report prompt.
Exact Shapley values are computed over all subsets of the report's sentences (Findings sentences and Impression statements).

The 527-study evaluation pool contains all test studies with five to eight Findings sentences (at least one normal or negated and at least one abnormal), at most nine total sentences, and full reports within both models' context limits (at most 256 tokens).
Normal or negated sentences are identified by matching standard negation and normal-anatomy terms (\emph{no}, \emph{not}, \emph{normal}, \emph{unremarkable}, \emph{symmetric}, \emph{preserved}, \emph{patent}, \emph{intact}, and \emph{flow voids}).
For each study, the abnormal-sentence share is the sum of positive Shapley values on abnormal Findings sentences divided by the sum of absolute Shapley values across all sentences of the report.

\section{External Retrieval on ViBMR}
\label{app:vibmr}

We evaluate zero-shot external transfer on \nVibmrStudies{} brain MRI studies from 704 patients in ViBMR \citep{le2026vibmr}.
Each study has one to four scans (median three), resampled to the same voxel grid as MR-RATE.
To adapt Vietnamese reports with local templates and follow-up recommendations to English MR-RATE conventions, we translate them using local Qwen3.8-27B-FP8 with an MR-RATE glossary.
We remove Impression recommendations and any Findings sentences occurring in at least 5\% of ViBMR reports (a higher threshold than MR-RATE's 1\% given the smaller 728-study corpus), order the remaining Findings sentences by anatomical region, and retain the first non-recommendation statement in each Impression.
For \icl, the same local Qwen3.8-27B-FP8 pipeline extracts abnormality items from the translated reports.
Every model trained on MR-RATE is evaluated with full-report (F+I) queries at the checkpoint selected on the MR-RATE validation split.

\begin{table}[t]
\centering
\footnotesize
\renewcommand{\arraystretch}{0.95}
\setlength{\tabcolsep}{2.5pt}
\begin{tabularx}{\columnwidth}{l*{6}{N}}
\toprule
 & \multicolumn{3}{c}{Report$\to$Image} & \multicolumn{3}{c}{Image$\to$Report} \\
\cmidrule(lr){2-4} \cmidrule(lr){5-7}
Method & \hd{R@1} & \hd{R@5} & \hd{R@10} & \hd{R@1} & \hd{R@5} & \hd{R@10} \\
\midrule
FullViT & \vbFullViTRone & \vbFullViTRfive & \vbFullViTRten & \vbFullViTItor & \vbFullViTItorRfive & \vbFullViTItorRten \\
\hlip & \ul{\vbHLIPRone} & \vbHLIPRfive & \ul{\vbHLIPRten} & \ul{\vbHLIPItor} & \ul{\vbHLIPItorRfive} & \ul{\vbHLIPItorRten} \\
\hlip + slice & \ul{\vbHLIPsliceRone} & \ul{\vbHLIPsliceRfive} & \vbHLIPsliceRten & \vbHLIPsliceItor & \vbHLIPsliceItorRfive & \vbHLIPsliceItorRten \\
\icl & \vbICLRone & \vbICLRfive & \vbICLRten & \vbICLItor & \vbICLItorRfive & \vbICLItorRten \\
\oursrow \method & \textbf{\vbRCFRone} & \textbf{\vbRCFRfive} & \textbf{\vbRCFRten} & \textbf{\vbRCFItor} & \textbf{\vbRCFItorRfive} & \textbf{\vbRCFItorRten} \\
\bottomrule
\end{tabularx}
\caption{External retrieval between full reports and studies on ViBMR for models trained on MR-RATE (\%). ``+ slice'' adds slice attention. \icl is queried with LLM-extracted report items. Best in bold, second best underlined, per column.}
\label{tab:vibmr}
\end{table}

Retrieval recall drops substantially relative to MR-RATE across all models despite the smaller candidate pool (\cref{tab:vibmr}), mirroring the single-digit R@1 of privately pretrained public checkpoints on MR-RATE (\cref{tab:main_retrieval}) and reflecting cross-institution shifts in acquisition, scan composition, and LLM-adapted phrasing.
Among models trained on MR-RATE, \method leads on every metric in both directions.
From report to image, it reaches \vbRCFRone\% R@1 and \vbRCFRten\% R@10, compared with \vbHLIPRone\% and \vbHLIPRten\% for \hlip and \vbICLRone\% and \vbICLRten\% for \icl.
From image to report, it reaches \vbRCFItor\% R@1 and \vbRCFItorRten\% R@10 versus \vbHLIPItor\% and \vbHLIPItorRten\% for \hlip and \vbICLItor\% and \vbICLItorRten\% for \icl, with the wider report-to-image margin matching ViBMR's boilerplate-stripped queries and \partalign's report-to-study loss.

\end{document}